\documentclass[10pt,twocolumn,letterpaper]{article}

\usepackage[pagenumbers]{cvpr} %

\makeatletter\@namedef{ver@everyshi.sty}{}\makeatother
\usepackage{xspace}
\usepackage{placeins} %
\newcommand{\ours}{HOI2ROI\xspace}        %
\newcommand{\bench}{HOI2ROI-Bench\xspace} %
\newcommand{\sonic}{SONIC\xspace}
\newcommand{\gone}{Unitree G1\xspace}
\usepackage{bbm}
\usepackage{multirow}

\usepackage{pifont}

\definecolor{cvprblue}{rgb}{0.21,0.49,0.74}
\usepackage[pagebackref,breaklinks,colorlinks,allcolors=cvprblue]{hyperref}
\usepackage{algorithm}
\usepackage{algpseudocode}

\def\confName{CVPR}
\def\confYear{2027}

\definecolor{oldgray}{RGB}{140,140,140}
\definecolor{newblue}{RGB}{0,70,180}
\definecolor{commentorange}{RGB}{220,120,0}

\newif\ifrevision
\revisionfalse          %

\ifrevision
    \newcommand{\oldtext}[1]{{\color{oldgray}#1}}

\else
    \newcommand{\oldtext}[1]{}

\fi

\title{HOI2ROI: Toward Reliable Indoor Humanoid Loco-Manipulation from Generated Human-Object Interaction}  %

\author{
Tuan Anh Tran$^{1,9,*}$\quad
Phan Trong Dai$^{2,*}$\quad
Quoc Bao Pham$^{3,*}$\quad
Viet-Thanh Nguyen$^{4}$\\
Mai Thanh Nhat Truong$^{1}$\quad
Hieu Cao$^{2}$\quad
Omair Shahzad Bhatti$^{1}$\quad
Alexander Fabisch$^{1}$\\
Erwin Wu$^{5}$\quad
Melya Boukheddimi$^{1}$\quad
An Thai Le$^{4,6,8}$\quad
Vien Anh Ngo$^{4,6}$\\
Duy Minh Ho Nguyen$^{1,7,10}$\quad
Jan Peters$^{1,8}$\quad
Daniel Sonntag$^{1,9}$\\[0.6em]
{\small
$^{1}$German Research Center for Artificial Intelligence (DFKI), Germany\quad
$^{2}$University of Science, VNU-HCM, Vietnam}\\
{\small
$^{3}$Swinburne University of Technology, Australia\quad
$^{4}$VinRobotics, Vietnam\quad
$^{5}$Institute of Science Tokyo, Japan}\\
{\small
$^{6}$VinUniversity, Vietnam\quad
$^{7}$University of Stuttgart, Germany\quad
$^{8}$Technical University of Darmstadt, Germany}\\
{\small
$^{9}$University of Oldenburg, Germany\quad
$^{10}$Max Planck Research School for Intelligent Systems, Germany}\\[0.3em]
{\small\tt \{tuan.tran, ho\_minh\_duy.nguyen, daniel.sonntag\}@dfki.de}
}

\begin{document}
\twocolumn[{%
\renewcommand\twocolumn[1][]{#1}%
\maketitle
\begin{center}
  \vspace{-2.2em}
  \includegraphics[width=\textwidth]{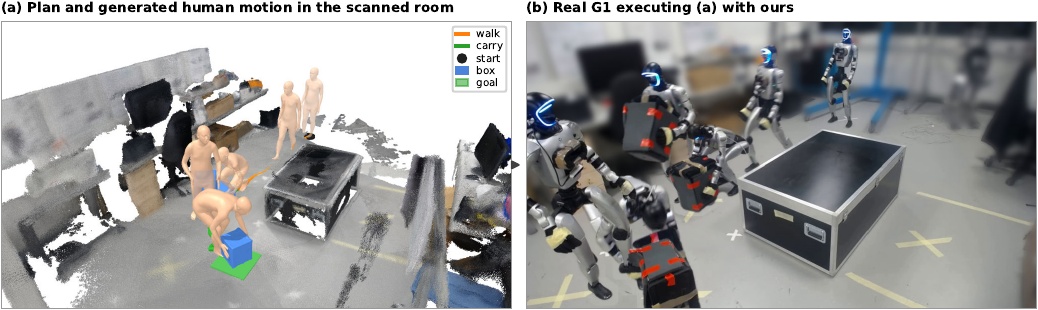}
  \captionof{figure}{
  \textbf{\ours enables reliable execution of off-the-shelf generated human--object interactions on a real humanoid.} 
\textbf{(a)} Given a route in a scanned room (walk: orange; carry: green), a \emph{frozen} HOI generator (HOIFHLI~\cite{wu2025hoifhli}) synthesizes a kinematically imperfect human motion plan. 
\textbf{(b)} Rather than retraining the generator, \ours bridges the embodiment and artifact gap at execution time on a real \gone using only onboard LiDAR: \emph{online latent steering} prevents pace drift and obstacle collisions during locomotion, while a \emph{flaw-aware fine-tuned tracker} recovers a clean physical grasp to lift and place the box within 3\,cm of the goal. Naive chaining with \sonic~\cite{Luo_2026} achieves \textbf{0\%} pickup success, whereas \ours reaches \textbf{88.7\%} on \bench and \textbf{88.3\%} in real-world trials.}
  \label{fig:teaser}
\end{center}
\vspace{0.6em}
}]
{\renewcommand{\thefootnote}{*}\footnotetext{Equal contribution.}}
\begin{abstract}
Teaching humanoids human-like whole-body interactions in everyday rooms is bottlenecked by data: robot teleoperation is costly to scale, and motion capture covers few objects and scenes. Two recent advances could lift this bottleneck. Generative human--object interaction (HOI) models synthesize diverse rearrangement motions in 3D scenes, and foundation trackers such as \sonic~\cite{Luo_2026} imitate unseen human motions on real humanoids. Together, they would turn any HOI generator into a zero-shot skill planner. Yet chaining them fails: generated motions contain penetrations and floating objects, and the tracker drifts in pace and position, so the robot closes its hands next to the box and bumps into furniture. Rather than retraining the generator for each robot, we keep it \emph{frozen} and make the \emph{execution} robust. Our method, \ours, builds on \sonic with two simple components. \emph{Online latent steering} shifts \sonic's tokens along a calibrated basis to keep pace with the plan and avoid obstacles, without any training. Instead of engineering rewards, \emph{flaw-aware augmentation} fine-tunes \sonic on references corrupted the way generators fail, so it recovers the intended interaction rather than copying the flaws; a gate uses this fine-tuned \sonic for interaction and the original one for walking. To evaluate this setting, we introduce \bench, 346 tasks from three HOI generators in rooms reconstructed from real scans. Trained only on OMOMO~\cite{li2023omomo} pick-and-place, \ours raises the pickup success rate from 0\% to 88.7\% in single rooms and 87.1\% in multi-room houses, generalizes to unseen generators and rooms, and reaches 88.3\% on a real \gone. To our knowledge, this is the first work to pose, solve, and benchmark the direct execution of off-the-shelf generated HOI, on a real humanoid in real indoor scenes. Project page: \url{https://hoi2roi.github.io/}.
\end{abstract}
\vspace{-0.5cm}

\section{Introduction} \label{sec:intro}

Bringing humanoid robots into homes, factories, and assistive-care environments requires safe, human-like whole-body loco-manipulation across diverse, cluttered rooms~\cite{Haddadin2016, 10769964, spexard2007human}. Today, acquiring these skills is fundamentally bottlenecked by data: real-world robot teleoperation is prohibitively expensive to scale, while studio motion capture (MoCap) covers only narrow object sets and sterile layouts~\cite{li2023omomo,jiang2024trumans}. Meanwhile, two parallel breakthroughs have matured in isolation. Generative HOI models now synthesize rich, language-conditioned 3D interactions in complex scenes~\cite{li2024chois,wu2025hoifhli,zou2026infbagel,jiang2024lingo}, while foundation motion trackers such as \sonic~\cite{Luo_2026}, which is trained on over 100M frames, execute agile whole-body motions on real humanoids like the \gone. \textbf{Bridging these two capabilities would be transformative}: any off-the-shelf HOI generator could serve as an instant, zero-shot skill planner in unseen human environments, enabling humanoids to autonomously execute tasks and collect their own real-world interaction data without human teleoperation.

In practice, however, this bridge is broken. Simply chaining an HOI generator directly to \sonic fails completely on real rearrangement tasks (\cref{fig:teaser}), achieving a \textbf{0\% pickup success rate}. While prior retargeting and tracking methods~\cite{luo2023phc,he2024omnih2o,ji2026exbody2,chen2025gmt,ze2025twist,liao2025beyondmimic,yang2025omniretarget,araujo2026gmr,zhao2025resmimic,weng2025hdmi,allshire2025videomimic,wang2025physhsi,yu2026omnicontact} assume clean MoCap or reconstructed video inputs, deploying generated motions on physical hardware exposes two coupled failure modes:
\begin{itemize}
    \item \textbf{Generation-side physical artifacts:} Evaluated only with perceptual metrics on virtual humans, HOI generators routinely produce hands penetrating objects, floating boxes, knee collisions, and unbalanced poses (\cref{fig:motivation}).
    \item \textbf{Tracker-side execution drift:} Even when a reference is physically valid, embodiment mismatches and tracking inaccuracies cause the robot to lag behind the reference pace and drift spatially, thus closing its hands centimeters away from the object or colliding with obstacles.
\end{itemize}
Recent methods mostly fix motions \emph{upstream} by retraining generators in robot space, post-processing trajectories, or filtering samples, or they use generated motion as training data for task-specific policies~\cite{wang2026vlk,xie2026grail,lin2025simgenhoi,zhang2026physmodpo,memmesheimer2026s3}. Upstream fixes often require per-generator or per-robot retraining, and they do not explicitly address the closed-loop drift that emerges only during physical rollout. This raises our central question:

\begin{figure}[t]
  \centering
  \includegraphics[width=0.85\columnwidth]{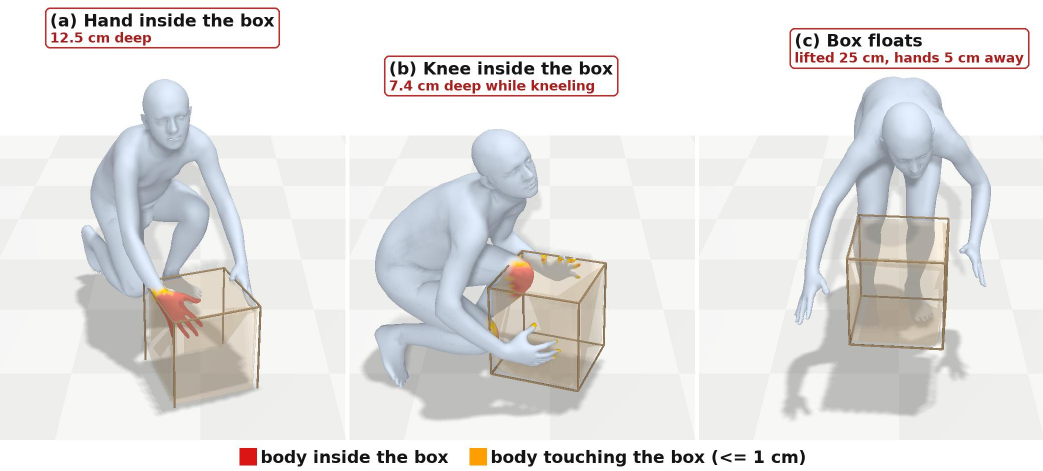}
  \vspace{-0.3cm}
  \caption{\textbf{Physical artifacts in generated HOI motions break naive tracking.}
Because off-the-shelf generators (e.g., HOIFHLI~\cite{wu2025hoifhli} on \bench) optimize perceptual plausibility rather than contact physics, their outputs exhibit severe interpenetration and floating errors. Blindly imitating these trajectories causes a standard tracker to collide with the object \textbf{(a, b)} or close its hands in mid-air \textbf{(c)}, directly motivating our \emph{flaw-aware augmentation} during tracker fine-tuning.}
  \label{fig:motivation}
  \vspace{-0.5cm}
\end{figure}

\begin{center}
\vspace{-0.2cm}
\emph{Can we reliably execute imperfect, off-the-shelf generated human--object interactions on a real humanoid in cluttered indoor scenes?}
\vspace{-0.1cm}
\end{center}

We answer this with \ours (\cref{fig:overview}), a simple, generator-agnostic framework that keeps the HOI generator \emph{frozen} and resolves both failure modes at execution time. To eliminate \emph{tracker-side} drift without additional training, we introduce \textbf{online latent steering}: we calibrate a displacement basis in \sonic's universal token space in simulation and shift latent tokens online using onboard LiDAR localization so the robot stays synchronized with the plan and clear of obstacles. To overcome \emph{generation-side} artifacts, we fine-tune \sonic with \textbf{flaw-aware augmentation}, corrupting clean OMOMO floor-pickup motions with synthetic penetrations and floating offsets so the controller learns to recover the \emph{intended} physical grasp rather than imitate flaws. A lightweight \textbf{gated switch} activates the fine-tuned tracker near object contact while preserving the frozen \sonic policy for general locomotion (without gating, pickup success drops from 88.7\% to 51.1\%).

To benchmark generated HOI execution systematically, we introduce \bench, spanning 346 floor-to-floor rearrangement tasks across 280 reconstructed real rooms~\cite{baruch2021arkitscenes,ramakrishnan2021hm3d} with three state-of-the-art generators~\cite{li2024chois,wu2025hoifhli,zou2026infbagel}. \ours boosts pickup success from \textbf{0\% to 88.7\%}, lowers scene collisions from 28.4\% to 14.6\%, and generalizes zero-shot across unseen generators and rooms. On a physical \gone using only onboard LiDAR, \ours achieves an \textbf{88.3\% pickup success rate} across 60 real-world trials (vs.\ 0\% for \sonic).

\noindent In summary, our contributions are:
\begin{itemize}
  \item \textbf{Diagnosis of generative-to-real humanoid failure modes:} To our knowledge, the first study of  executing off-the-shelf HOI generators on a real humanoid in indoor scenes, separating generation-side physical artifacts from tracker-side execution drift in pace and position.
  \item \textbf{\ours:} A lightweight, generator-agnostic execution framework combining zero-training \emph{online latent steering}, \emph{flaw-aware tracker fine-tuning}, and \emph{gated locomotion/interaction switching}.
  \item \textbf{\bench:} A large-scale benchmark of 346 generated rearrangement tasks in 280 real-scan indoor environments for evaluating physical executability.
  \item \textbf{Real-world deployment:} Validation on a physical \gone in two reconstructed indoor scenes, with 88.3\% pickup success over 60 trials (vs.\ 0\% for \sonic).
\end{itemize}

\section{Related Work}
\label{sec:related}

\paragraph{Human--object and human--scene interaction generation.}
Kinematic generators synthesize human motion conditioned on scenes and objects~\cite{wang2022humanise,huang2023scenediffuser,jiang2024trumans,jiang2024lingo}. They range from object-motion-guided synthesis~\cite{li2023omomo} and diffusion models of HOI~\cite{xu2023interdiff,peng2025hoidiff} to controllable, waypoint-conditioned rearrangement~\cite{li2024chois}, LLM-planned interactions from high-level instructions~\cite{wu2025hoifhli}, and real-time human--object--scene generation~\cite{zou2026infbagel}. Physical plausibility is encouraged only softly, through guidance terms or post-hoc optimization, and evaluation relies on perceptual and kinematic metrics computed on a virtual human. Physics-based character methods~\cite{xu2025intermimic,tevet2025closd} add simulation, but for a simulated human rather than a robot. We treat these generators as frozen black boxes and, for the first time, evaluate them by whether a real humanoid can execute their outputs.

\vspace{-0.4cm}
\paragraph{Human-to-humanoid retargeting and motion tracking.}
Learning-based trackers imitate human motion on simulated characters and humanoid robots~\cite{luo2023phc,tessler2024maskedmimic,he2024h2o,he2024omnih2o,fu2024humanplus,ji2026exbody2,he2025asap,he2025hover,chen2025gmt,ze2025twist,liao2025beyondmimic}, culminating in foundation-scale controllers such as \sonic~\cite{Luo_2026}. Retargeting quality strongly affects tracking~\cite{araujo2026gmr}. OmniRetarget~\cite{yang2025omniretarget} preserves agent--object--terrain contacts with an interaction mesh under hard constraints, solved offline per sequence, and SceneBot~\cite{chen2026scenebot} conditions tracking on per-link contact labels. Robustness to imperfect references has been approached by randomizing motion commands~\cite{Luo_2026}, by architectures that aggregate noisy references~\cite{ma2026rgmt}, and by fine-tuning a tracker against a single frozen locomotion generator~\cite{zhang2026locogen}. These works assume clean motion-capture input or a single, known source of noise. In contrast, we target the structured artifacts of generated HOI, shared across generators, keep the original foundation tracker for walking, and fine-tune a copy of it only for interaction.
\vspace{-0.4cm}
\paragraph{Humanoid loco-manipulation and scene interaction.}
Interactive humanoid skills have been learned with object-aware residuals on top of general trackers~\cite{zhao2025resmimic}, from human videos~\cite{weng2025hdmi,allshire2025videomimic,humanx2026}, with motion priors for scene interaction~\cite{wang2025physhsi}, with distance-field interaction representations~\cite{lessmimic2026}, and with contact-flow interfaces that chain meta-skills~\cite{yu2026omnicontact}. Mimicking-Bench~\cite{mimickingbench2024} evaluates humanoid--scene interaction learned from human references in synthetic household scenes. These methods rely on clean demonstrations or task-specific training and are mostly evaluated in simulation or on a few objects. We instead execute arbitrary generated rearrangement motions in rooms reconstructed from real scans. Unlike ResMimic, which adds a residual on top of a frozen general tracker, we switch to a fully fine-tuned version of the tracker for the interaction phase and train it to recover the intended interaction from deliberately corrupted references.
\vspace{-0.4cm}
\paragraph{Executing generated motion on humanoids.}
A rapidly growing line of work feeds generated motion to humanoid controllers. Text-to-motion models are made executable by fine-tuning the generator with a whole-body controller in the loop~\cite{zhang2026physmodpo,roboforge2026}, by physics-guided sampling~\cite{safeflow2026}, by streaming generation into a tracker~\cite{textop2026}, or by selecting the best of several samples under a fixed tracker~\cite{memmesheimer2026s3}. For object interaction, generated videos are lifted to 4D reference motions~\cite{xie2026grail,bi2026genhoi,chen2026imagine2real,xu2026dream2act}, and HOI generators are co-trained with the tracker~\cite{lin2025simgenhoi} or used as guidance priors for reinforcement learning~\cite{kalaria2025dreamcontrol}. Closest to our setting, VLK~\cite{wang2026vlk} re-trains a CHOIS-style generator directly in the \gone's kinematic space to synthesize training data in reconstructed scenes. It handles artifacts with post-hoc foot-contact IK, wrist-pose matching, and a penetration filter, but does not analyze how or why generated motions fail on the robot. Most of these approaches correct the motion \emph{upstream}, in the generator or the data, which typically requires re-training per generator or robot. GRAIL~\cite{xie2026grail} also adapts the tracker, adding a learned residual to \sonic's latent and fine-tuning it on scene terrain, but uses the generated motion as training data for task-specific policies rather than executing it directly. Its residual targets the grasp and leaves the walk open-loop; in our experiments, GRAIL drifts from the plan and collides with the scene as much as \sonic (\cref{sec:main_results}). Failures that arise only during execution, such as pace drift and embodiment-induced collisions, have received little attention. We keep off-the-shelf human-space generators frozen and make the \emph{execution} robust.
\vspace{-0.4cm}
\paragraph{Guidance and steering of motion controllers.}
A pretrained motion model can be corrected at test time during generation, by optimizing the initial noise~\cite{ma2025inferencetimescaling,wagenmaker2025dsrl}, by cost guidance~\cite{janner2022diffuser,chung2023dps,xiao2023safediffuser}, or by selecting samples~\cite{yang2024diffusiones,wu2023tds,memmesheimer2026s3}; these need access to each generator's sampler. After generation, the reference can be deformed~\cite{ratliff2009chomp,kalakrishnan2011stomp,paraschos2013promp}, which requires knowing what the tracker can still follow. During execution, reactive filters correct a velocity command~\cite{borenstein1991vfh,fox1997dwa,fiorini1998,khansarizadeh2012ds,ames2017cbf}, but \sonic follows a whole-body reference. Our latent steering acts like such a filter, but applies its correction to \sonic's token.  DSRL~\cite{wagenmaker2025dsrl} also steers through a latent input, but learns the steering with reinforcement learning, whereas we calibrate it from rollouts without training.

\vspace{-0.2cm}
\section{Method}
\label{sec:method}

\begin{figure*}[t]
  \centering
  \includegraphics[width=0.97\textwidth]{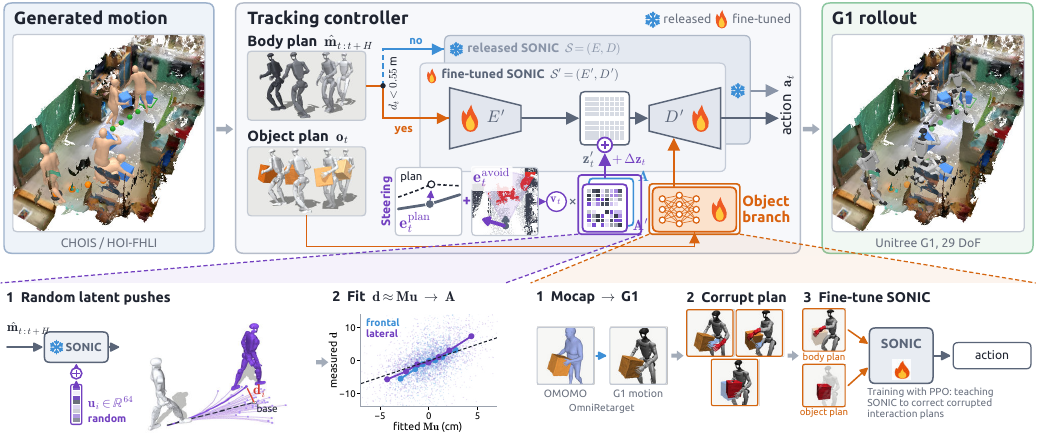}
  \vspace{-0.5cm}
  \caption{
  \textbf{\ours executes generated HOI motions with a frozen generator and a steered, flaw-aware \sonic.}
  \textbf{Top:} A frozen HOI generator synthesizes a human--object motion in the scanned room, which is retargeted to the \gone as a body plan $\hat{\mathbf{m}}_{t:t+H}$ and an object plan $\mathbf{o}_t$. A gate keeps the released \sonic $\mathcal{S}$ in control for walking and switches to the fine-tuned $\mathcal{S}'$, which also receives the object plan through an object branch, once the robot is within $d_t < 0.55$\,m of the box. At every step, \emph{online latent steering} (purple) blends the plan error $\mathbf{e}^{\text{plan}}_t$ with the obstacle-avoidance direction $\mathbf{e}^{\text{avoid}}_t$ into a direction $\mathbf{v}_t$ and shifts the token by $\Delta\mathbf{z}_t = \mathbf{v}_t^{\top}\mathbf{A}$ (or $\mathbf{A}'$ for $\mathcal{S}'$).
  \textbf{Bottom left (steering basis, offline):} random pushes $\mathbf{u}_i$ on the token of the frozen \sonic move the pelvis by $\mathbf{d}_i$ after 3\,s; a ridge-regression fit $\mathbf{d} \approx \mathbf{M}\mathbf{u}$ yields the basis $\mathbf{A}$.
  \textbf{Bottom right (flaw-aware fine-tuning):} OMOMO mocap is retargeted to the \gone, its body and object plans are corrupted the way generated HOI fails (penetrating or missing hands, misplaced boxes), and \sonic is fine-tuned with PPO to recover the intended interaction from the corrupted plans.}
  \label{fig:overview}
  \vspace{-0.3cm}
\end{figure*}

\subsection{Problem formulation}
\label{sec:problem}
Given a reconstructed scene, a movable object, and a goal, a planner computes collision-free waypoints $\mathcal{W}$, and a frozen HOI generator $G$ (\eg HOIFHLI~\cite{wu2025hoifhli}) synthesizes a human motion and object trajectory $(\mathbf{H}_{1:T}, \mathbf{O}_{1:T}) = G(\mathbf{O}_0, \mathcal{W})$ along them. We retarget the human motion to the robot with OmniRetarget~\cite{yang2025omniretarget} and obtain the kinematic reference $\hat{\mathcal{R}} = \{(\hat{\mathbf{m}}_t, \hat{\mathbf{O}}_t)\}_{t=1}^{T}$, with robot joint angles and root pose $\hat{\mathbf{m}}_t$ and object pose $\hat{\mathbf{O}}_t$ (\cref{fig:overview}, top). The task succeeds if the robot, tracking $\hat{\mathcal{R}}$, brings the object to the goal.

At step $t$, the robot observes its proprioception $\mathbf{s}_t$, its root pose $\mathbf{T}_t$, and the estimated object pose $\tilde{\mathbf{O}}_t$.

\vspace{-0.4cm}
\paragraph{\sonic.}
\sonic~\cite{Luo_2026} is a foundation motion tracker $\mathcal{S} = (E, D)$. Its encoder $E$ maps the next $H{=}10$ reference frames to a token $\mathbf{z}_t \in \mathbb{R}^{64}$ (two 32-dimensional FSQ tokens) in a universal token space, and its decoder $D$ maps the token and the proprioception to joint position targets for a PD controller:
\vspace{-0.2cm}
\begin{equation}
  \mathbf{a}_t = D(\mathbf{s}_t, \mathbf{z}_t), \qquad \mathbf{z}_t = E(\hat{\mathbf{m}}_{t:t+H}),
  \label{eq:sonic}
\end{equation}
with the reference expressed in the current root frame. The token is all the decoder knows about the reference, so shifting it changes the robot's motion; 
we use this for steering (\cref{sec:steering}).
\vspace{-0.4cm}
\paragraph{Where the errors come from.}
\label{sec:errors}
Tracking the reference with \sonic alone fails for two reasons: the generated HOI is imperfect, and \sonic, which is not trained on interaction, drifts from the planned path. We address the first with flaw-aware augmentation (\cref{sec:augmentation}) and the second with latent steering (\cref{sec:steering}). To interact at all, \sonic must also see the object, which we enable first (\cref{sec:interaction}). \Cref{fig:overview} shows how these components fit together.

\subsection{Object-aware \sonic}
\label{sec:interaction}
\sonic does not observe the object, so it cannot adjust its grasp to where the object actually is. We give it an object input $\mathbf{o}_t = (\hat{\mathbf{O}}_{t:t+H}, \mathbf{x}^{\text{wrist}\rightarrow\text{obj}}_t, \tilde{\mathbf{O}}_t)$ with the future reference object poses $\hat{\mathbf{O}}_{t:t+H}$, the wrist-to-object vectors $\mathbf{x}^{\text{wrist}\rightarrow\text{obj}}_t$, and the estimated object pose $\tilde{\mathbf{O}}_t$, all in the robot root frame, through an added object branch (\cref{fig:overview}, top). We then fine-tune the full model to $\mathcal{S}' = (E', D')$ (\cref{sec:augmentation}). With the token shift $\Delta\mathbf{z}_t$ from online steering (\cref{sec:steering}), the action is
\vspace{-0.2cm}
\begin{equation}
  \mathbf{a}_t = D'\big(\mathbf{s}_t,\; \mathbf{z}'_t + \Delta\mathbf{z}_t,\; \mathbf{o}_t\big), \qquad \mathbf{z}'_t = E'(\hat{\mathbf{m}}_{t:t+H}).
  \label{eq:controller}
\end{equation}
Since fine-tuning on the little interaction data degrades \sonic's general tracking, we use the original $\mathcal{S}$ for navigation without the object and $\mathcal{S}'$ for interaction; a gate hands control to $\mathcal{S}'$ once the robot is close to the box (\cref{fig:overview}, top).
\vspace{-0.3cm}
\subsection{Online latent steering}
\label{sec:steering}
Even a perfect tracker drifts during execution: the robot lags behind or leads the reference, and its body bumps into furniture that the generated motion passes closely or cuts through. Instead of editing the reference, we shift the token in \cref{eq:controller} along a calibrated basis that moves the robot in the frontal or lateral direction of the planned path.
\vspace{-0.3cm}
\paragraph{Steering basis (offline).}
Surprisingly, a linear map suffices to steer \sonic through its token (\cref{fig:overview}, bottom left). Over sampled rollouts using OMOMO, we hold a random push $\mathbf{u}_i \in \mathbb{R}^{64}$ on the token and record the pelvis offset $\mathbf{d}_i \in \mathbb{R}^{2}$ (frontal, lateral) after 3\,s, relative to the unpushed rollout. Stacking them as rows of $\mathbf{U}$ and $\mathbf{D}$, ridge regression gives the basis
\vspace{-0.2cm}
\begin{equation}
  \mathbf{A} = (\mathbf{M}^{+})^{\top}, \quad \mathbf{M} = \mathbf{D}^{\top}\mathbf{U}(\mathbf{U}^{\top}\mathbf{U} + \lambda\mathbf{I})^{-1},
\end{equation}
so that adding $\mathbf{v}^{\top}\mathbf{A}$ to the token continuously steers the motion in the direction of $\mathbf{v} = (v_{\text{f}}, v_{\text{l}})$, forward or backward and to either side, accumulating an offset of about $\mathbf{v}$\,cm over 3\,s. This gives a consistent and precise way to push the robot in a desired direction at each step. We calibrate one basis per model, $\mathbf{A}$ for $\mathcal{S}$ and $\mathbf{A}'$ for $\mathcal{S}'$.

\begin{figure}[t]
  \centering
  \includegraphics[width=0.43\linewidth]{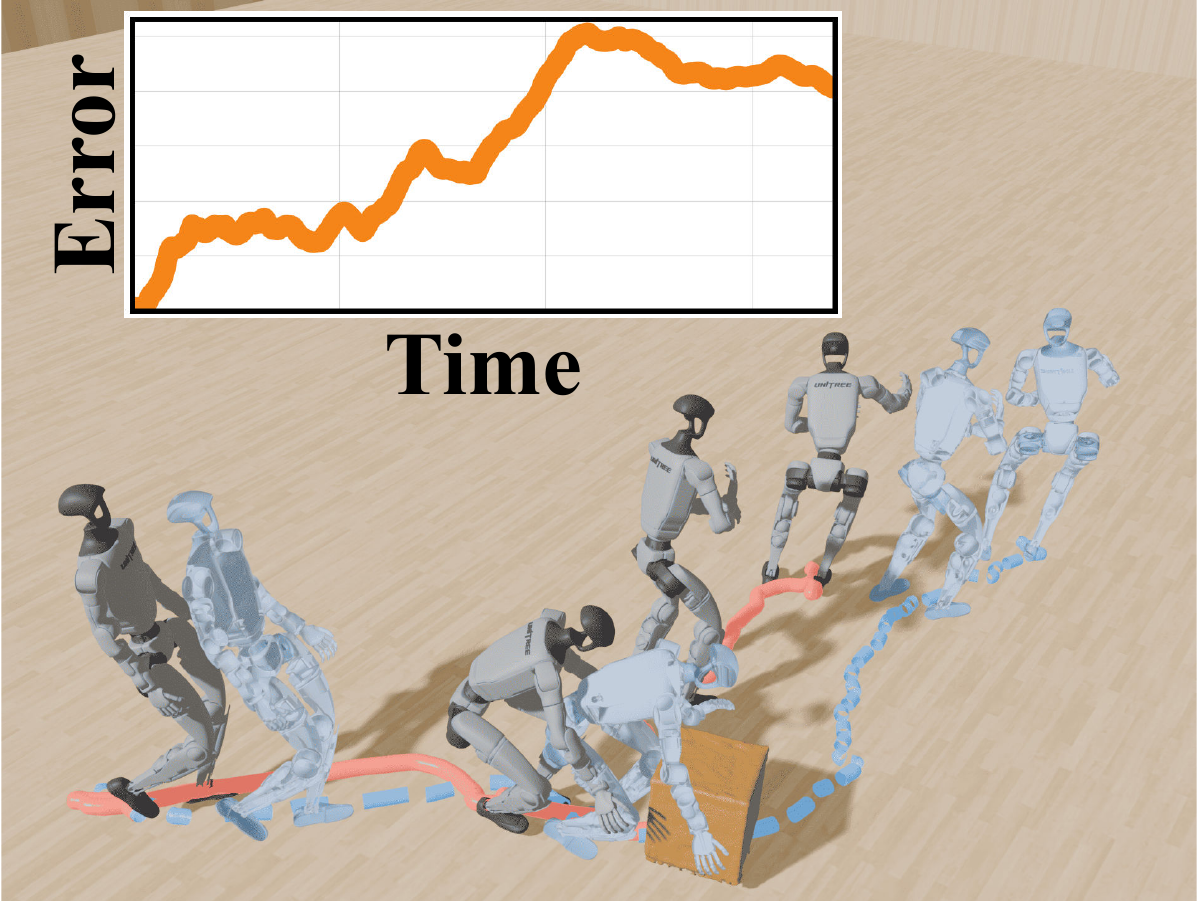}\hspace{2pt}%
  \includegraphics[width=0.43\linewidth]{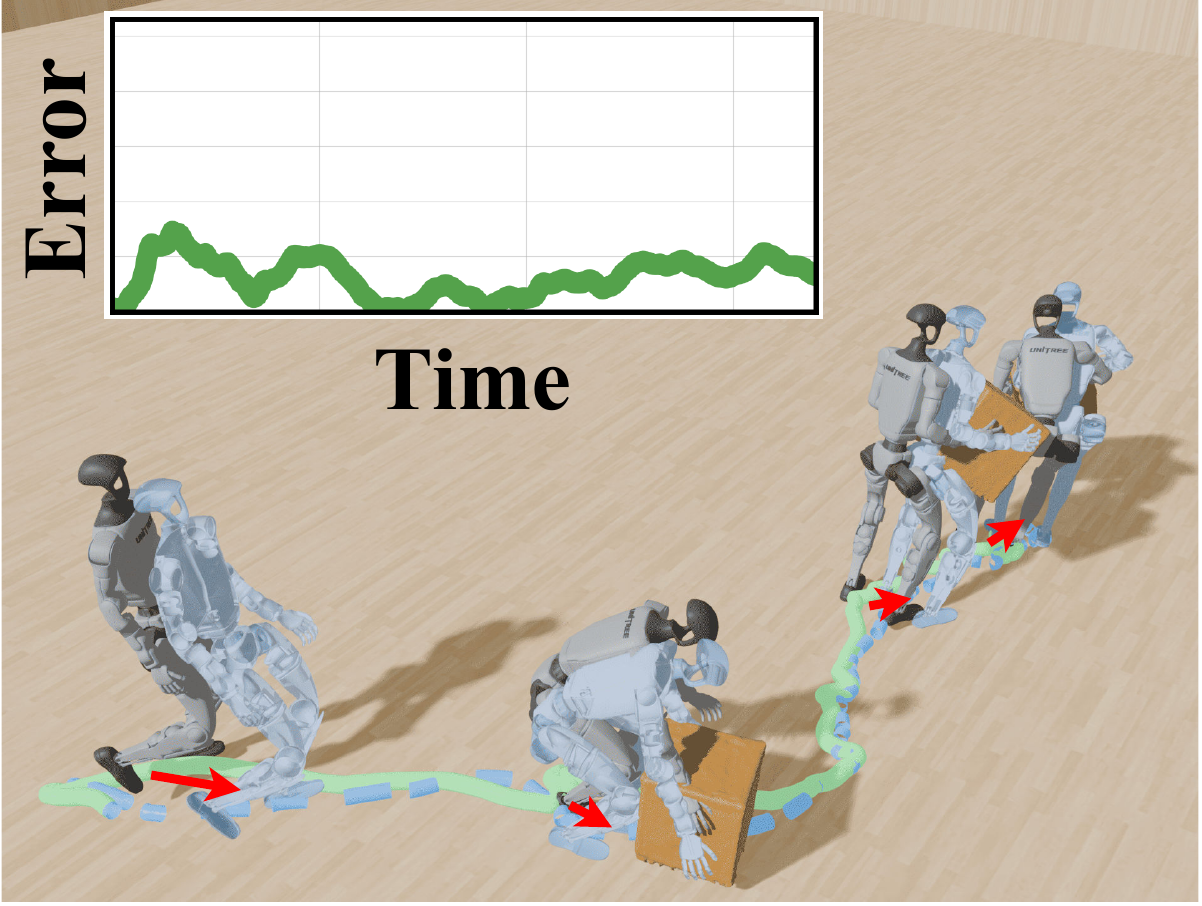}\\[2pt]
  \includegraphics[width=0.43\linewidth]{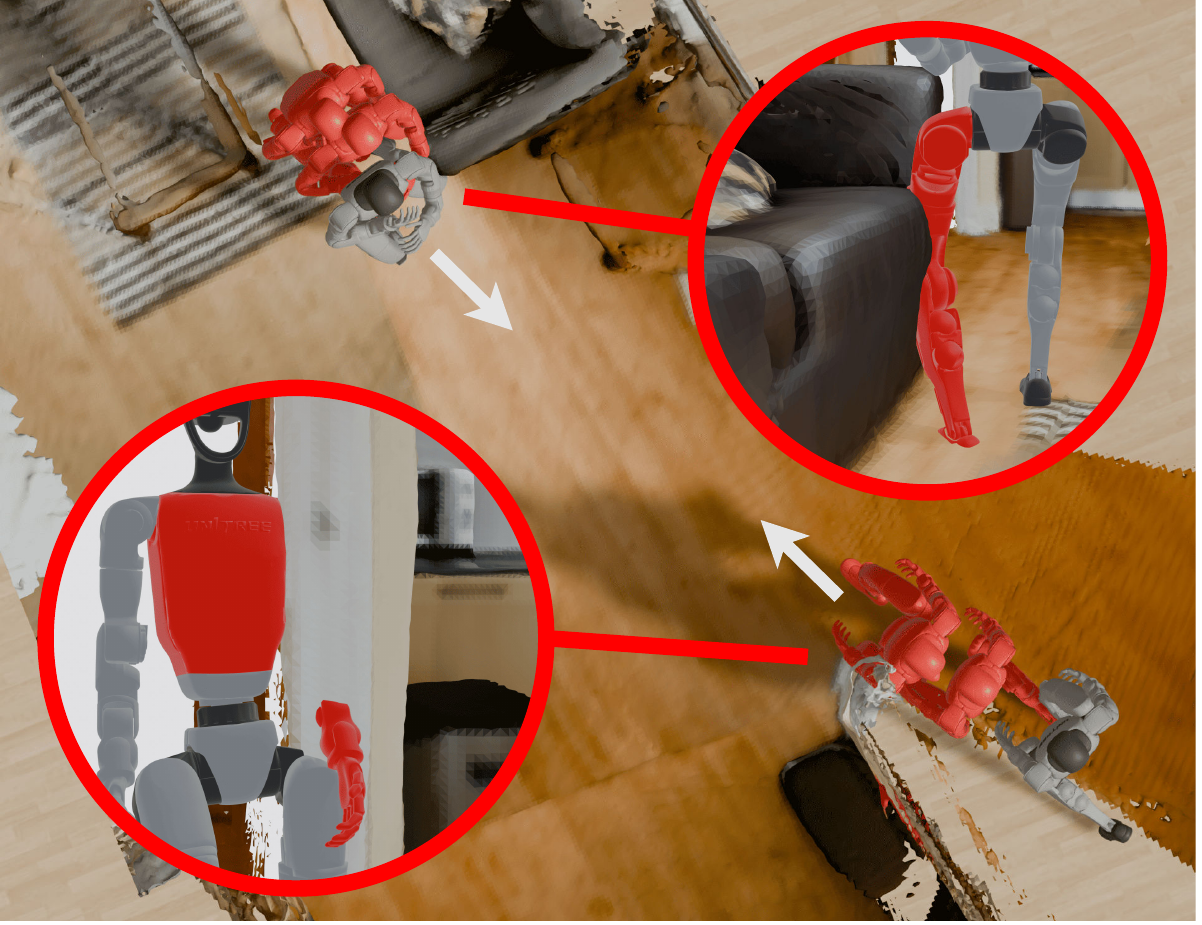}\hspace{2pt}%
  \includegraphics[width=0.43\linewidth]{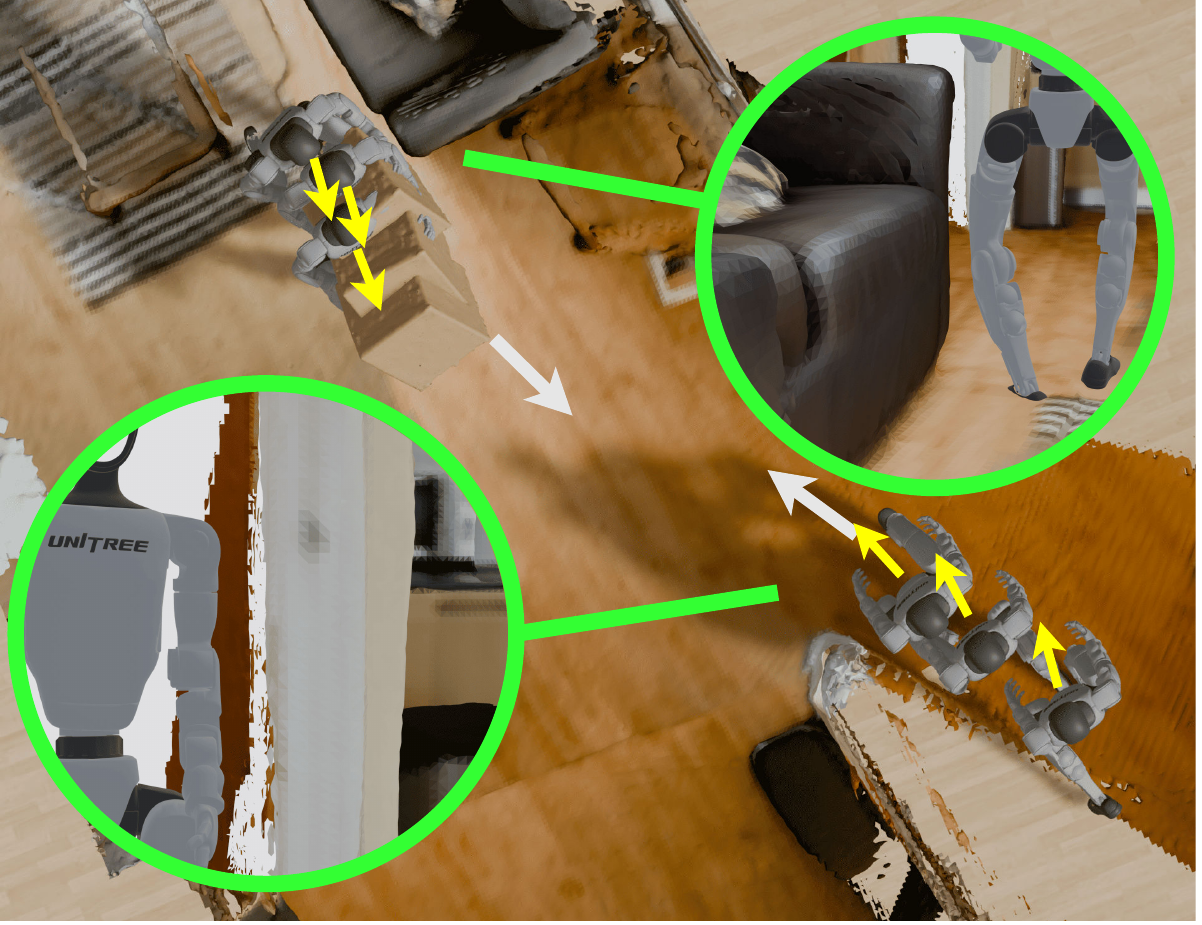}
  \caption{
\textbf{Online latent steering reduces execution drift and scene collisions without retraining.}
Unsteered \sonic~\cite{Luo_2026} (left) compared with \ours (right). \textbf{Top (pace \& position):} Open-loop \sonic drifts from the plan (orange), reaching the box late and missing the grasp, whereas latent token shifts keep \ours on the plan (green) for a clean pickup. \textbf{Bottom (collision avoidance):} Unsteered \sonic clips furniture and doorframes (red), while \ours pushes sideways via token shifts (yellow arrows) to keep clearance (green).}
  \label{fig:qual_steer}
  \vspace{-0.5cm}
\end{figure}
\vspace{-0.3cm}
\paragraph{Plan and avoidance steering (online).}
At each control step (50\,Hz), we steer in a direction $\mathbf{v}_t$ that combines two goals: staying on the plan and avoiding obstacles (purple in \cref{fig:overview}; examples in \cref{fig:qual_steer}). 
The \emph{plan} direction $\mathbf{e}^{\text{plan}}_t = \hat{\mathbf{p}}_t - \mathbf{p}_t$ is the error between the reference pelvis position $\hat{\mathbf{p}}_t$ and the measured pelvis position $\mathbf{p}_t$, both expressed in the plan's heading frame (frontal, lateral). For avoidance, we check a frontal cone around the heading in a 2D distance field of the static scene (on the real robot, the onboard LiDAR scan can be used instead) and compute the frontal clearance $c_t$ to the nearest obstacle.
When the path ahead is blocked, the \emph{avoidance} direction $\mathbf{e}^{\text{avoid}}_t$ is a lateral push toward the side of the cone with more clearance. We blend only the lateral component and keep the frontal component from the plan, so the robot sidesteps obstacles without accelerating toward them:
\vspace{-0.3cm}
\begin{equation}
  \mathbf{v}_t = k\big[\mathbf{\Lambda}_t\,\mathbf{e}^{\text{plan}}_t + (\mathbf{I}-\mathbf{\Lambda}_t)\,\mathbf{e}^{\text{avoid}}_t\big], \qquad
  \Delta\mathbf{z}_t = \mathbf{v}_t^{\top}\mathbf{A},
  \label{eq:steer}
\end{equation}
where $\mathbf{\Lambda}_t = \mathrm{diag}(1, \alpha_t)$ and $\alpha_t = 1 - \frac{1}{2}\max(0, 1 - c_t/c_0)$ with engagement distance $c_0 = 0.4$\,m. Thus, $\alpha_t = 1$ when the path ahead is clear and decreases linearly to $0.5$ as an obstacle gets closer. Avoidance is faded near the grasp, around lift-off, and near the goal, where plan tracking takes over for precise manipulation. While $\mathcal{S}'$ acts, $\mathbf{A}'$ replaces $\mathbf{A}$. Steering requires no training and leaves the reference unchanged.

\subsection{Flaw-aware training augmentation}
\label{sec:augmentation}
A tracker that follows a flawed reference faithfully also fails faithfully. We therefore fine-tune \sonic on references that are deliberately corrupted the way generated HOI is, while rewarding the \emph{intended} interaction (\cref{fig:overview}, bottom right). This forces \sonic to learn to correct the flaws instead of reproducing them.
\vspace{-0.3cm}
\paragraph{Flaw model.}
We train on clean OMOMO~\cite{li2023omomo} pick-and-place clips and corrupt the two parts of the reference that $\mathcal{S}'$ sees, in the way we observe HOI generators fail:
\begin{itemize}
  \item \emph{Box flaws:} the future object poses $\hat{\mathbf{O}}_{t:t+H}$ are displaced by a random SE(3) transformation, with separate draws before and after the pick-up, and the box size is randomly scaled by a factor in $[0.5, 1.5]$, so the box floats, sinks, or is misplaced relative to the hands.
  \item \emph{Hand flaws:} the wrists in the future robot motion $\hat{\mathbf{m}}_{t:t+H}$ are pushed up to 8\,cm (a third of the box) into the box or away from it and rotated by up to 30$^\circ$, so the reference grasp penetrates or misses the box.
\end{itemize}
The estimated object pose $\tilde{\mathbf{O}}_t$ comes from a box estimator with simulated noisy, delayed measurements, which exposes the policy to real tracking errors.
\vspace{-0.3cm}
\paragraph{Training with PPO.}
We initialize $\mathcal{S}'$ from $\mathcal{S}$ and fine-tune all parameters on the robot's control path, keeping the universal quantizer frozen, PPO~\cite{schulman2017ppo} on OMOMO pick-and-place clips only. The actor sees the flawed reference; the critic sees the clean reference and the true box state. The reward is computed on the clean clip: the original \sonic tracking rewards, plus terms for matching the box pose and for pressing both hands on the box while carrying it,
\vspace{-0.2cm}
\begin{equation}
  r_t = r^{\text{\sonic}}_t + w_o\, r^{\text{box}}_t + w_p\, r^{\text{press}}_t.
\end{equation}
Here $r^{\text{box}}_t = \exp(-\|\Delta\mathbf{p}_t\|^2 - \Delta\theta_t^2)$ rewards a small position error $\Delta\mathbf{p}_t$ and rotation angle error $\Delta\theta_t$ between the simulated box and the clean reference box, and $r^{\text{press}}_t = \min_{h \in \{\text{l},\text{r}\}} \min(F^{h}_t / 10\,\text{N},\, 1)$ rewards the weaker of the two hands for pushing the box toward its centre with force $F^{h}_t$, while the reference holds the box. Since the reward ignores the flaws, copying the flawed reference does not pay off, and the policy learns to recover the intended interaction. We use $w_o = 1$ and $w_p = 0.5$. The reward is deliberately simple: two terms on top of \sonic's own, without heavy reward engineering.

\noindent Full details of training, network design, and the evaluation setup are reported in the appendix.

\begin{figure*}[htbp]
  \centering
  \includegraphics[width=0.75\textwidth]{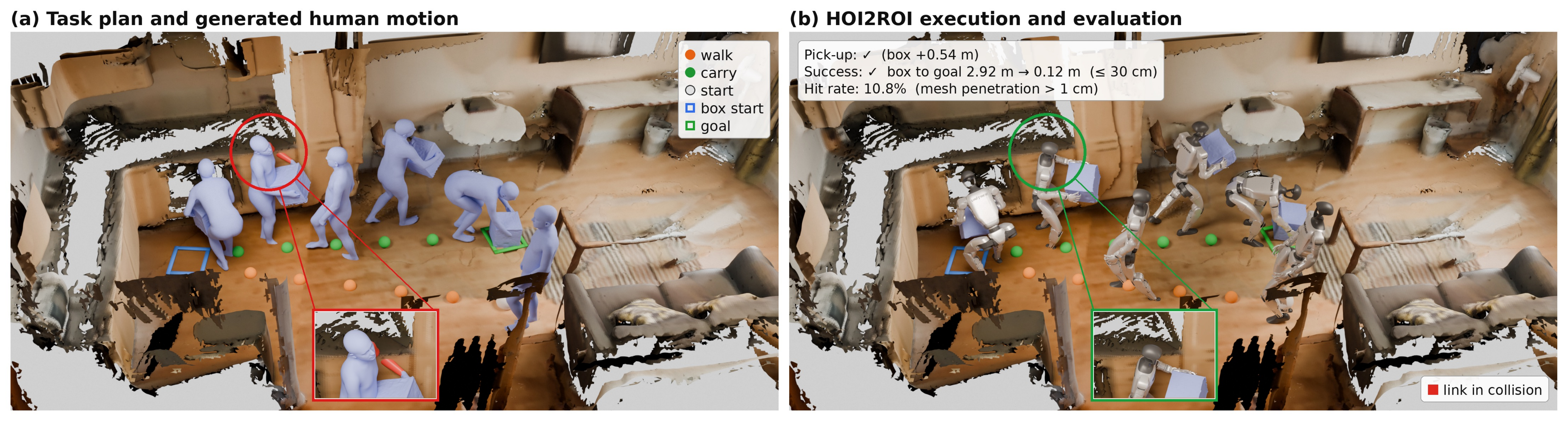}\hfill
  \includegraphics[width=0.24\textwidth]{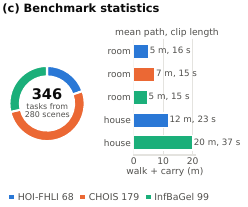}
  \caption{
  \textbf{\bench evaluates whole-body physical executability of generated HOI in real scanned environments.} 
\textbf{(a)} Even along a collision-free navigation route in a cluttered ARKitScenes room, off-the-shelf generators (HOIFHLI~\cite{wu2025hoifhli}) synthesize motions that clip through surrounding furniture (red inset). 
\textbf{(b)} Executing the sequence on a \gone with \ours avoids these embodiment-induced collisions (red highlights show unsteered contact violations) and completes the pickup and placement within 30\,cm of the goal. 
\textbf{(c)} Spanning \textbf{346 tasks across 280 reconstructed rooms and multi-room houses} from three generators (CHOIS~\cite{li2024chois}, HOIFHLI~\cite{wu2025hoifhli}, InfBaGel~\cite{zou2026infbagel}), \bench scales up to 20\,m, 37\,s trajectories, stress-testing long-horizon drift and scene clearance.}
  \label{fig:benchmark}
  \vspace{-0.4cm}
\end{figure*}

\section{Problem Setting and \bench}
\label{sec:bench}

\subsection{Benchmark construction}

HOI generators are judged by how plausible their motions look on a virtual human, not by whether a robot can execute them. A hand inside the box or a body cutting through a sofa looks harmless in a rendering, but makes a robot miss the grasp or hit the room. Real-robot tests are slow and cover few scenes, so we need a benchmark that runs many generated motions in realistic rooms and measures what a robot cares about: picking up the box, delivering it, and avoiding the furniture.

\bench (\cref{fig:benchmark}c) contains 346 floor-to-floor box-rearrangement tasks in 280 scenes: scanned single rooms (ARKitScenes~\cite{baruch2021arkitscenes}) and multi-room houses (HM3D~\cite{ramakrishnan2021hm3d}). Each task places a human start, a box, and a goal at random in the free space (in HM3D, in another room), connected by a collision-free path. Frozen HOI generators (HOI-FHLI~\cite{wu2025hoifhli}, CHOIS~\cite{li2024chois}, InfBaGel~\cite{zou2026infbagel}) synthesize the human and box motion along this path, which we retarget to the \gone as the robot's plan. The generators do not see the scene, so the plans contain floating or penetrating hands, degenerate grasps, and bodies that cut through furniture (\cref{fig:motivation,fig:benchmark}){; the plans penetrate the scene in 13.4\% (single-room) and 5.1\% (multi-room) of their frames. We evaluate in Isaac Lab with a random box size (25--30\,cm in width) and mass (0.3--0.7\,kg) per episode. The policies never see these generators or scenes in training, so \bench measures generalization to unseen scenes and flawed plans.

\vspace{-0.2cm}
\subsection{Metrics}
\vspace{-0.1cm}
We report all metrics in percentages except Fid., pooled over the episodes of each scene type (single-room, multi-room) and averaged over the 10 repetitions. Let $d$ be the 3-D distance between the box and the goal; $d_\text{init}$ and $d_\text{final}$ are its values at the first and last frame.
\textbf{Pick.} is the rate of episodes in which the robot picks up the box: the box stays at least $\min(30\,\text{cm},\, 0.5\,h_\text{ref})$ above the floor, where $h_\text{ref}$ is the lift height of the plan, for 15 consecutive frames while the robot is upright and a wrist is in contact with the box.
$\le$30\,cm and $\le$10\,cm are the rates of episodes that pick up the box, release it at the end and finish with $d_\text{final}$ below the threshold.
\textbf{Prog.} measures progress toward the goal: $\operatorname{clip}(1 - d_\text{final}/d_\text{init}, 0, 1)$ if the box was picked up and $0$ otherwise.
\textbf{Hit} is the percentage of frames in which any \gone link penetrates the scanned scene mesh by more than 1\,cm, $\mathrm{Hit} = \frac{100}{T}\sum_t \mathbbm{1}[d_t > 1\,\text{cm}]$, where $d_t$ is the maximum penetration depth at frame $t$.
\textbf{Fid.} measures how closely the robot follows the plan: the distance between the robot pelvis position $\mathbf{p}_t$ and the planned pelvis position $\mathbf{p}^{\mathrm{ref}}_t$, weighted by the planned displacement $\Delta d_t = \|\mathbf{p}^{\mathrm{ref}}_{t,\mathrm{xy}} - \mathbf{p}^{\mathrm{ref}}_{t-1,\mathrm{xy}}\|_2$, and the final path-weighted distance over the episode $E = \sum_t \|\mathbf{p}_t - \mathbf{p}^{\mathrm{ref}}_t\|_2\, \Delta d_t / \sum_t \Delta d_t$.

\vspace{-0.3cm}
\section{Experiments}
\label{sec:exp}
\vspace{-0.2cm}
\subsection{Setup}

  \textbf{Training.} \quad Each policy is trained on a GPU with 512 parallel environments and 24 steps per environment per iteration (12{,}288 transitions), 5 PPO epochs with 4 mini-batches, $\gamma{=}0.99$, $\lambda{=}0.95$, and actor learning rate
  $2{\times}10^{-5}$. One iteration takes about 3.2\,s on an RTX~5090, \ie roughly one hour per 1k iterations. We allot 20k iterations per run, save a checkpoint every 1k iterations and report the best checkpoint. Ablations use the same recipe and selection rule. 
    \\
  \textbf{Simulation.} \quad In simulation, the root pose comes from odometry with drift, and the object pose comes from the box estimator of \cref{sec:augmentation}, fed with simulated noisy measurements. On the real robot (\cref{sec:real}), the root pose comes from LiDAR localization in the reconstructed scene. The robot has no camera for the object; we assume its initial pose is known, \eg from multi-view cameras, LiDAR tracking, or given with the task. In our experiments, the estimator is fed with box fits to the LiDAR points, about once per second, until the grasp. The distance field used for avoidance is a 2D Euclidean signed distance field (ESDF) of the static scene geometry between 0.10 and 1.40\,m above the floor.

\begin{table*}[htbp]
  \centering
  \setlength{\tabcolsep}{7pt}
  \renewcommand{\arraystretch}{0.9}
  \tiny
  \resizebox{\textwidth}{!}{%
  \begin{tabular}{l *{12}{c}}
    \toprule
    & \multicolumn{6}{c}{Single-room Bench}
    & \multicolumn{6}{c}{Multi-room Scenes} \\
    \cmidrule(lr){2-7} \cmidrule(lr){8-13}
    Method
    & Pick.$\uparrow$ & $\leq$30\,cm$\uparrow$
    & $\leq$10\,cm$\uparrow$ & Prog.$\uparrow$
    & Fid.$\downarrow$ & Hit$\downarrow$
    & Pick.$\uparrow$ & $\leq$30\,cm$\uparrow$
    & $\leq$10\,cm$\uparrow$ & Prog.$\uparrow$
    & Fid.$\downarrow$ & Hit$\downarrow$ \\
    \midrule
    Base reference motion
    & -- & -- & -- & -- & 0.00 & 13.4
    & -- & -- & -- & -- & 0.00 & 5.1\\
    
    SONIC~\cite{Luo_2026}
    & 0.0 & 0.0 & 0.0 & 0.0 & 0.50 & 28.4
    & 0.0 & 0.0 & 0.0 & 0.0 & 0.70 & 28.7 \\
    GRAIL~\cite{xie2026grail}\smash{$^\ddagger$}
    & -- & -- & -- & -- & 0.50 & 31.1
    & -- & -- & -- & -- & 0.80 & 35.4 \\
    OmniRetarget~\cite{yang2025omniretarget}
    & 0.0 & 0.0 & 0.0 & 0.0 & 2.00 & 40.2
    & 0.0 & 0.0 & 0.0 & 0.0 & 6.84 & 35.3 \\
    ResMimic~\cite{zhao2025resmimic}
    & 0.1 & 0.0 & 0.0 & 0.0 & 1.79 & 40.5
    & 0.0 & 0.0 & 0.0 & 0.0 & 5.31 & 50.5 \\
    ULTRA ~\cite{he2026ultra}
    & 7.4 & 0.0 & 0.0 & 1.6 & 0.93 & 39.8
    & 11.2 & 0.0 & 0.0 & 1.5 & 1.78 & 24.3 \\
    OmniContact ~\cite{yu2026omnicontact}
    & 49.7 & 12.6 & 4.3 & 23.3 & 0.53 & 27.3
    & 42.1 & 3.7 & 1.2 & 13.3 & 1.81 & 26.4 \\
    SceneBot~\cite{chen2026scenebot}
    & 8.8 & 4.8 & 1.3 & 6.9 & 0.74 & 33.1
    & 18.8 & 12.1 & 6.2 & 14.6 & 1.43 & 25.1 \\
    \midrule
    \ours
    & \textbf{88.7} & \textbf{81.5}
    & \textbf{41.2} & \textbf{83.5}
    & \textbf{0.12} & \textbf{14.6}
    & \textbf{87.1} & \textbf{69.6}
    & \textbf{34.2} & \textbf{77.2}
    & \textbf{0.18} & \textbf{6.0} \\
    \bottomrule
  \end{tabular}%
  }
  \vspace{-0.3cm}
  \caption{
    \textbf{\ours substantially improves box-delivery success over all baselines in both single-room and multi-room settings.}
    Pick.: pick-up rate; $\leq$30\,cm / $\leq$10\,cm: episodes with final box-to-goal distance below the threshold; Prog.: normalized delivery progress; Fid.: robot-to-reference distance (m); Hit: scene-collision metric; all but Fid.\ in \%.
    $^\ddagger$Released policy drives three-finger hands that do not match our setup; only tracking metrics are reported.
  }
  \label{tab:main}
  \vspace{-0.4cm}
\end{table*}

\subsection{Main results on \bench}
\label{sec:main_results}

\paragraph{Blind to the object.} \sonic and SceneBot do not observe the box, so they cannot correct a planned reach that misses it: \sonic copies the plan's arm motion and never grips the box, and SceneBot stays out of reach (pick-up 8.8\% / 18.8\%). \ours conditions on the estimated box pose and reaches for where the box actually is.
\vspace{-0.3cm}
\paragraph{Faithful to flawed plans.} OmniRetarget, ResMimic, ULTRA, and OmniContact are trained on clean references, so they reproduce the plan's errors. On the CHOIS plan of \cref{fig:qual_baselines}, which puts a hand inside the box, OmniContact grasps the bottom edge and drops the box, ULTRA lifts it but loses balance under the infeasible link targets, and even \sonic fine-tuned on clean OMOMO holds it at the top until it slips out. Across \bench, OmniRetarget and ResMimic almost never pick up the box, ULTRA lifts it in 7.4\% / 11.2\% of episodes but never delivers it, and OmniContact picks it up most often (49.7\% / 42.1\%) but delivers only 12.6\% / 3.7\%. Trained on plans with corrupted hand and box placements, \ours ignores the misplaced target, presses its palms flat on the box faces, and picks up the box in 88.7\% / 87.1\% of episodes.
\vspace{-0.3cm}

\paragraph{Open-loop drift.}
Every tracker follows the plan relative to its own body, so small errors
accumulate over long walks: the robot reaches the box away from the planned
grasp location and grazes the furniture that the plan passes closely
(\cref{fig:qual_steer}, left).
Object-aware residuals do not fix this.
GRAIL~\cite{xie2026grail} also builds on \sonic and learns a latent residual
for object interaction, but the walk it inherits stays open-loop:
its Fid.\ (0.50 / 0.80\,m) and Hit (31.1\% / 35.4\%) are as high as
those of \sonic (0.50 / 0.70\,m, 28.4\% / 28.7\%).%
Latent steering closes this loop at test time without retraining,
pulling the robot back onto the plan and sideways away from obstacles
(\cref{fig:qual_steer}, right).
\ours thus has the lowest tracking error
(Fid.\ 0.12 / 0.18\, vs.\ 0.50--2.00 / 0.70--6.84\, for the baselines)
and the fewest scene collisions
(Hit 14.6\% / 6.0\% vs.\ 27.3--40.5\% / 24.3--50.5\%).

\begin{figure}[t]
  \centering
  \includegraphics[width=0.49\textwidth]{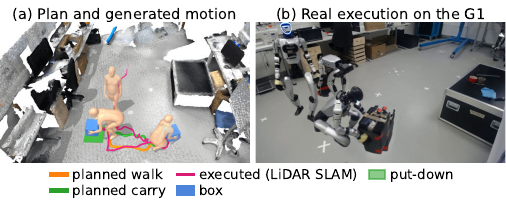}
  \vspace{-0.3cm}
  \caption{\textbf{\ours transfers generated interactions to a physical humanoid with centimeter-level precision.} \textbf{(a)} A frozen HOIFHLI~\cite{wu2025hoifhli} generator synthesizes human motion along planned walk and carry routes (orange, green) in the scanned room. Closed-loop \emph{online latent steering} with onboard LiDAR SLAM aligns the executed path (magenta) with the plan. \textbf{(b)} Real-world rollout on a \gone at the same three stages. \emph{Flaw-aware tracker fine-tuning} enables reliable grasping and delivery within \textbf{2cm} of the goal for this trial (88.3\% pickup success over 60 trials).}
  \label{fig:real}
  \vspace{-0.4cm}   
\end{figure}

\begin{figure*}[htbp]
  \centering
  \includegraphics[width=0.9\textwidth]{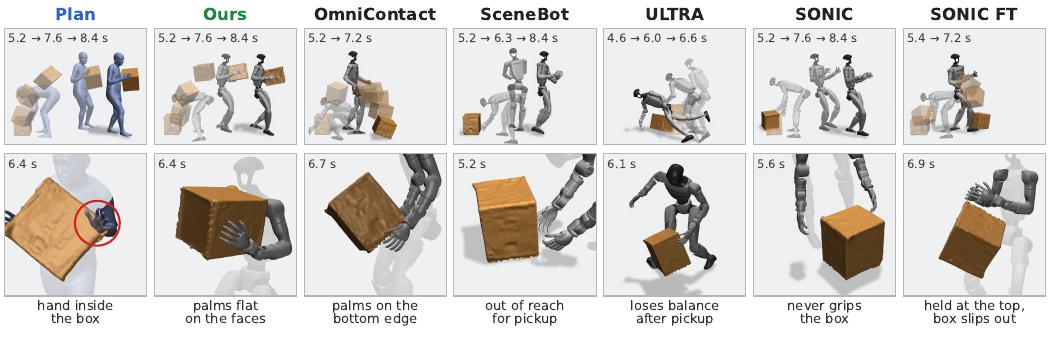}
  \vspace{-0.3cm}
  \caption{\textbf{Baselines reproduce the errors of a flawed plan, while \ours recovers the intended grasp.} A CHOIS plan places a hand inside the box (red circle). Top: afterimages of the pickup; bottom: close-up of the grasp. \ours places its palms flat on the box faces, whereas the baselines grasp the bottom edge (OmniContact), stay out of reach (SceneBot), lose balance (ULTRA), never grip the box (\sonic), or hold it at the top until it slips out (\sonic FT).}
  \label{fig:qual_baselines}
  \vspace{-0.3cm}
\end{figure*}

\begin{table*}[htbp]
  \centering
  \resizebox{\textwidth}{!}{%
  \begin{tabular}{l ccccc *{12}{c}}
    \toprule
    & & & \multicolumn{2}{c}{Steer.} &
    & \multicolumn{6}{c}{Single-room Bench}
    & \multicolumn{6}{c}{Multi-room Scenes} \\
    \cmidrule(lr){4-5} \cmidrule(lr){7-12} \cmidrule(lr){13-18}
    Method & Tuning & Aug. & Plan & Avoid. & Gate
    & Pick.$\uparrow$ & $\leq$30\,cm$\uparrow$
    & $\leq$10\,cm$\uparrow$ & Prog.$\uparrow$
    & Fid.$\downarrow$ & Hit$\downarrow$
    & Pick.$\uparrow$ & $\leq$30\,cm$\uparrow$
    & $\leq$10\,cm$\uparrow$ & Prog.$\uparrow$
    & Fid.$\downarrow$ & Hit$\downarrow$ \\
    \midrule
    \multicolumn{18}{l}{\textit{Base model}} \\
    \sonic{} (original)
    & -- & -- & -- & -- & --
    & 0.0 & 0.0 & 0.0 & 0.0 & 0.50 & 28.4
    & 0.0 & 0.0 & 0.0 & 0.0 & 0.70 & 28.7 \\
    \sonic{} (fine-tuned)
      & Full & -- & -- & -- & $\checkmark$
      & 67.7 & 56.0 & 17.7 & 61.6 & 0.17 & 18.5
      & 45.0 & 37.9 & 15.0 & 43.0 & 0.29 & 14.5 \\
      \midrule
      \multicolumn{18}{l}{\textit{(a) Augmentation is needed}} \\
      \ours{} (w/o aug., avoid.)
      & Full & -- & $\checkmark$ & -- & $\checkmark$
      & 80.1 & 67.2 & 23.7 & 73.8 & \underline{0.12} & 17.3
      & 62.1 & 48.3 & 20.8 & 58.1 & 0.26 & 12.5 \\
      \ours{} (w/o aug.)
      & Full & -- & $\checkmark$ & $\checkmark$ & $\checkmark$
      & 79.5 & 66.4 & 22.6 & 71.6 & \textbf{0.11} & \underline{15.3}
      & 64.1 & 49.5 & 22.0 & 59.3 & \underline{0.19} & \underline{6.7} \\
    \midrule
    \multicolumn{18}{l}{\textit{(b) Walking gate is needed}} \\
    \ours{} (w/o gate, avoid.)
    & Full & $\checkmark$ & $\checkmark$ & -- & --
    & 51.1 & 45.8 & 19.1 & 46.9 & 0.60 & 24.2
    & 32.5 & 27.5 & 10.4 & 29.5 & 2.34 & 30.9 \\
    \midrule
    \multicolumn{18}{l}{\textit{(c) Steering is needed}} \\
    \ours{} (w/o steering)
    & Full & $\checkmark$ & -- & -- & $\checkmark$
    & 84.6 & 77.2 & 36.9 & 79.5 & 0.15 & 18.0
    & 69.6 & 57.5 & 26.7 & 63.4 & 0.29 & 13.1 \\
    \ours{} (w/o avoid.)
    & Full & $\checkmark$ & $\checkmark$ & -- & $\checkmark$
    & \textbf{90.9} & \textbf{84.2} & \textbf{41.8} & \textbf{85.7} & \textbf{0.11} & 16.9
    & \underline{80.8} & \underline{64.2} & \underline{32.5} & \underline{72.2} & 0.21 & 10.8 \\
    \ours{} (Full).
    & Full & $\checkmark$ & $\checkmark$ & $\checkmark$ & $\checkmark$
    & \underline{88.7} & \underline{81.5} & \underline{41.2} & \underline{83.5} & \underline{0.12} & \textbf{14.6}
    & \textbf{87.1} & \textbf{69.6} & \textbf{34.2} & \textbf{77.2} & \textbf{0.18} & \textbf{6.0} \\
    \bottomrule
  \end{tabular}%
  }
  \vspace{-0.3cm}
  \caption{
    \textbf{Every component of \ours is needed, and the walking gate matters most.}
    Aug.: flaw-aware augmentation; Steer.: latent steering for plan matching (Plan) and obstacle avoidance (Avoid.); Gate: the original \sonic walks until the hand is 0.55\,m from the box.
    Metrics as in \cref{tab:main}. Best in \textbf{bold}, second best \underline{underlined}.}
  \label{tab:ablation_aug_steer}
  \vspace{-0.5cm}
\end{table*}
\vspace{-0.3cm}
\subsection{Ablations}
\Cref{tab:ablation_aug_steer} isolates each component; row (b) has no obstacle avoidance and is compared with \ours (w/o avoid.). \\
\textbf{Flaw-aware augmentation drives the grasp.} Fine-tuning on OMOMO lets \sonic deliver the box to some degree (success within 30\,cm from 0\% to 56.0\% / 37.9\%), and augmentation is the largest further gain, adding 21.2 / 19.6 points. Removing it from the full model lowers pick-up by 9.2 / 23.0 points (88.7\%$\to$79.5\%, 87.1\%$\to$64.1\%): a policy trained on clean plans cannot recover a grasp when the plan's hands float, penetrate, or miss the box, as \sonic fine-tuned without augmentation in \cref{fig:qual_baselines}, 
which follows the misplaced hand to the box top until it slips out. \\
\textbf{The walking gate is essential.} Allowing the fine-tuned network to walk roughly halves success within 30\,cm (45.8\% / 27.5\%), increases tracking error (0.11$\to$0.60\,m / 0.21$\to$2.34\,m), and triples multi-room collisions (10.8\%$\to$30.9\%). Fine-tuning on short clips degrades \sonic's long-range locomotion, which the gate preserves. 
\textbf{Steering matters more on longer routes.} Without any steering, success within 30\,cm drops by 4.3 points in single rooms but by 12.1 in multi-room houses, where drift accumulates over longer
  walks. Plan matching reduces tracking error (0.15$\to$0.11\,m / 0.29$\to$0.21\,m), while avoidance cuts multi-room collisions (10.8\%$\to$6.0\%) and increases success there by 5.4 points, at a 2.7-point cost in single rooms.

\begin{table}[htbp]
  \centering
  \scriptsize
  \setlength{\tabcolsep}{4pt}
  \renewcommand{\arraystretch}{0.9}
  \begin{tabular}{l ccc}
    \toprule
    Method & Pick.$\uparrow$ & Deliv.\ err.\,(cm)$\downarrow$ & Pos.\ err.\,(m)$\downarrow$ \\
    \midrule
    \sonic & 0.0  & --   & 0.201 \\
    \ours  & 88.3 & 17.8 & 0.097 \\
    \bottomrule
  \end{tabular}
  \vspace{-0.2cm}
  \caption{\textbf{On the real \gone, \ours picks up the box in 88.3\% of trials, \sonic never.} 60 trials in 2 scenes. Pick.: pick-up rate (\%); Deliv.\ err.: box-to-goal distance; Pos.\ err.: mean positional error compared to reference motion.}
  \label{tab:real}
  \vspace{-0.8cm}
\end{table}

\vspace{-0.2cm}
\subsection{Real-world evaluation on \gone}
\label{sec:real}

\vspace{-0.2cm}
\paragraph{Setup.}
We evaluate the full pipeline on the \gone in two indoor scenes (\cref{fig:teaser,fig:real}). 
Each scene is reconstructed from a scan, with floor markers defining possible initial and goal positions for the box. The reconstruction also serves as the map for LiDAR localization. For each task, the system plans collision-free waypoints between two markers. HOIFHLI~\cite{wu2025hoifhli} generates human--object motion along these waypoints, which \ours executes as the robot's reference motion. Without a camera, the box pose is estimated from onboard LiDAR points, initialized at its known starting pose, introducing errors. Each scene has 5 initial--goal pairs, each tested 6 times (60 trials total). We report pick-up success and mean delivery error (final horizontal box-to-goal distance).\\
\textbf{Results.}
Despite the errors in the estimated box pose, \ours picks up the box in 53 of 60 trials (88.3\%) and delivers it with a mean error of 17.8\,cm (\cref{tab:real}); \cref{fig:real} shows one run. During execution, the robot pelvis stays on average 0.097\,m from the reference pelvis, versus 0.201\,m for \sonic. \sonic, tracking the same reference motions, 
never picks up the box in 60 trials.

\FloatBarrier
\vspace{-0.3cm}
\section{Conclusion}
\vspace{-0.3cm}
\label{sec:conclusion}

We studied whether a humanoid can directly execute human--object interactions synthesized by an off-the-shelf generator. Naively chaining a frozen HOI generator with \sonic fails on every task, because generated motions carry physical artifacts and the tracker drifts in pace and position. \ours keeps the generator frozen and makes the execution robust instead: online
  latent steering keeps \sonic on the plan and clear of obstacles without any training, flaw-aware augmentation teaches a fine-tuned \sonic to recover the intended grasp from flawed references, and a gate keeps the original \sonic for walking. Trained only on OMOMO floor pick-and-place, \ours raises the pickup success rate on \bench from 0\% to 88.7\% in single rooms
  and 87.1\% in multi-room houses, and reaches 88.3\% on a real \gone using only onboard LiDAR. Our study is limited to rigid boxes moved between floor positions, assumes a known initial object pose, and steers with a static map that does not capture moving people. As future work, we plan to extend \bench with dynamic information, in particular automatically generated
  object-contact forces, to better capture physical interactions and reduce the sim-to-real gap from the outset.
\newpage
\textbf{LLM Usage Statement:} We used LLMs for proofreading and refining the writing. All content and experiments are the authors' own.

{
    \small
    \bibliographystyle{ieeenat_fullname}
    \bibliography{main}
}

\providecommand{\vid}[1]{video~#1}
\clearpage
\maketitlesupplementary
\appendix

\noindent
This supplementary material provides implementation details, benchmark
construction, and additional results for \ours.
Most importantly, \cref{supp:real} documents our real-world experiments: a
\gone with onboard LiDAR only executes human--object motions from a frozen,
off-the-shelf HOI generator in real indoor scenes, reliably picking up and
delivering the box where \sonic fails. We close with a discussion of failure
cases and limitations (\cref{supp:failures}).
We provide two versions of the supplementary video: a short 3-minute
overview and a longer 6-minute version that additionally shows the real-world
executions at greater length.
The long video summarizes the method (\vid{0:45}), shows results in simulation
(\vid{1:43}) and the real-world experiments (\vid{2:38}); timestamps such as
\vid{3:33} below refer to this long version.

\vspace{0.5em}
\setcounter{tocdepth}{2}
{\small\tableofcontents}
\vspace{1em}

\section{Training, Environment, and Reward Design}
\label{supp:training}

We fine-tune $\mathcal{S}'$ (\cref{sec:interaction}) in simulation so that it
recovers the intended interaction from a flawed reference (\cref{sec:augmentation}). Training uses OMOMO~\cite{li2023omomo}
only: 648 box pick-and-place clips, retargeted to the \gone together with the
box. From them we build 3{,}379 training pairs, each made of an actor
reference, which is either the clean reference or a flawed copy of it
(\cref{supp:augmentation}), and the
clean reference, which defines the critic input, the rewards, and the resets.
An episode starts at a frame of a training pair with the robot and the box in
the pose of the clean reference, and runs until the end of the clip; it terminates early when the robot or the box loses the reference.
The rest of this section describes the simulation and the network
(\cref{supp:env}), the randomization of the robot and of its perception
(\cref{supp:randomization}), the rewards (\cref{supp:rewards}), and the
training hyper-parameters (\cref{supp:hparams}).

\subsection{Environment and network details}
\label{supp:env}

\paragraph{Simulation.}
Training and evaluation run in Isaac Lab with the 29-DoF \gone and one dynamic
rigid box that collides with the robot. The physics step is 5\,ms and the policy
acts every 4 steps (50\,Hz), outputting joint position targets for a PD
controller, as in \sonic. The same simulation is used for \bench
(\cref{supp:bench_eval}). The simulator provides the true state only to the
critic and the rewards: the actor never reads the robot's root pose or the box
pose from it, but receives the drifting odometry and the box estimate of
\cref{supp:randomization}.

\paragraph{Observations.}
The actor is deployable: it sees noisy proprioception, the \emph{flawed}
reference $\hat{\mathbf{m}}_{t:t+H}$ and the object input $\mathbf{o}_t$ of
\cref{eq:controller}, with the box only through the box estimator
(\cref{supp:randomization}), as on the real robot (\cref{supp:real_loc}).
The critic is privileged: it sees the \emph{clean} reference, the true box
state, and the true wrist--box kinematics. All quantities are expressed in the
robot root frame.

\paragraph{Box estimate.}
The box estimator provides the estimated object pose $\tilde{\mathbf{O}}_t$ of
the object input (\cref{sec:interaction}) as a 16-dimensional vector in the
root frame with two parts. The \emph{box state} (12) is the estimated box
centre (3), its size (3), and two axes of its orientation (6). The
\emph{estimate status} (4) tells the policy how much to trust it: a freshness
value (1) that is 1 right after a measurement and decays towards 0 as the
estimate ages, and a one-hot phase (3) that says whether the estimate is still
the initial guess, comes from a measurement, or is inferred from the hands
while the box is held.

\paragraph{Network.}
We keep \sonic's architecture and weights and add only the object branch
(\cref{sec:interaction}, \cref{fig:overview}).
The object branch normalizes the object input $\mathbf{o}_t$ with a LayerNorm
and adds it, through a linear projection, to the pre-activation of the
decoder's first hidden layer. The projection is initialized to zero, so before
fine-tuning $\mathcal{S}'$ reproduces \sonic exactly. We fine-tune the encoder
of the robot reference and the decoder, including the new object branch. The
FSQ quantizer stays frozen, so $\mathcal{S}'$ keeps \sonic's token space. The
critic keeps \sonic's architecture but additionally receives the privileged
box state, and is trained from scratch.

\paragraph{Gating between $\mathcal{S}$ and $\mathcal{S}'$.}
During training, $\mathcal{S}'$ acts throughout the episode. At evaluation,
the gate hands control from $\mathcal{S}$ to $\mathcal{S}'$ once a planned
wrist comes within $d_t < 0.55$\,m of the planned box at any of the next 10
reference frames (the next 1\,s). It reads only the plan, never the simulated
or measured box, so it runs identically in simulation and on the robot. Its
distance is ablated in \cref{supp:abl_gate}.

\subsection{Domain randomization}
\label{supp:randomization}

\paragraph{Physics.}
We keep \sonic's domain randomization (friction, joint offsets, torso centre of
mass, pushes and observation noise) and only widen the mass randomization of
the torso and wrist links from $\times[0.8, 1.5]$ to $\times[0.8, 2.5]$. 
The box is randomized through the box flaws of \cref{sec:augmentation}
(details in \cref{supp:augmentation}); robustness beyond these ranges is
evaluated in \cref{supp:ood}.

\paragraph{Odometry.}
The robot's root pose is never read from the simulator. The box estimator
integrates a simulated odometry from the base velocity with a 2\,\% scale bias,
a velocity random walk, and a heading drift of 0.5$^\circ$/s plus
0.2$^\circ/\sqrt{\text{s}}$ noise, reset at the start of each episode, so the
robot's own position estimate drifts as on the real robot. The same error
model drives the latent steering at evaluation (\cref{sec:steering,sec:exp}).

\paragraph{Box estimator.}
On the real robot (\cref{supp:real_loc}) the box is not always visible: it
leaves the sensor's view, the hands occlude it near the grasp, and it cannot be
seen once carried. The estimator therefore switches between three phases.
\emph{Detect}: before the box is measured, the estimate is its known initial
pose, fixed in the world and moved with the drifting odometry.
\emph{Track}: measurements update the estimate; if none arrives for 1\,s while
the box should be visible, it returns to Detect.
\emph{Hold}: once both hands grasp the box during the planned lift, the box
position is computed from the hand poses until the hands open at the planned
release.
In simulation, measurements arrive at 10\,Hz from a noise model fitted to a
real box tracker, covering missed and wrong detections, pose error, and
latency. During training, its noise scale is drawn per episode from
$[0.75, 1.5]$, so the policy sees both cleaner and noisier estimates than at
deployment.

\subsection{Reward terms}
\label{supp:rewards}
We keep \sonic's robot tracking and regularization rewards unchanged, computed
against the clean reference, and add the box-tracking and hand-press rewards from \cref{sec:augmentation},
\begin{align*}
  r^{\text{box}}_t &= \exp\!\left(-\|\Delta\mathbf{p}_t\|^2                                -\Delta\theta_t^2\right),\\
  r^{\text{press}}_t &= \min_{h\in\{\text{l},\text{r}\}}
                    \min\!\big(\max(F^h_t,0)/10\,\text{N},\, 1\big),
\end{align*}
weighted by 1 and 0.5 on top of \sonic's reward. $\Delta\mathbf{p}_t$ and
$\Delta\theta_t$ are the position and rotation errors between the simulated
box and the clean reference box. $F^h_t$ is the force that hand $h$ exerts on
the box toward its centre, so pulling or tangential forces earn nothing and
the weaker hand sets the reward. The press term is active from 0.5\,s before
the reference lifts the box until it releases it, so the grip builds before
the box leaves the floor.

\subsection{Training hyper-parameters}
\label{supp:hparams}
The training setup is summarized in \cref{sec:exp}. We keep \sonic's PPO
hyper-parameters (learning rate schedule, epochs and
mini-batches, discount, GAE, clipping, episode length and adaptive start
sampling). Our changes concern the fine-tuning: $\mathcal{S}'$ is initialized
from the released \sonic, the pre-trained weights use a 10$\times$ smaller
learning rate than the new object branch.
\section{Benchmark Creation Pipeline}
\label{supp:dataset}

\bench is built in four steps (\cref{fig:supp_bench_pipeline}): we analyse a
scanned scene (\cref{supp:scene_filter}), sample a task and plan a
collision-free path through it (\cref{supp:pathgen}), let a frozen HOI generator
synthesize the human--box motion along the path and retarget it to the \gone
(\cref{supp:hoigen})
, and select the clips that form the benchmark
(\cref{supp:filter}). \Cref{supp:bench_eval} describes how an episode is
simulated and scored.

\begin{figure*}[t]
  \centering
  \includegraphics[width=\textwidth]{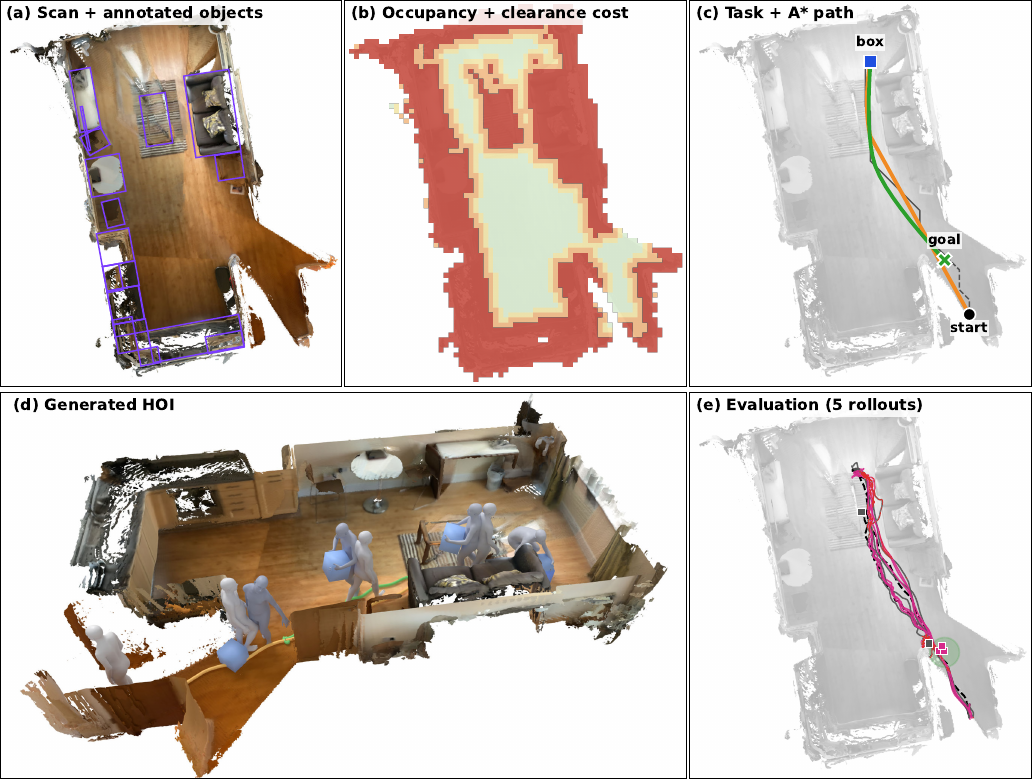}
  \caption{\textbf{Building one \bench task} (ARKitScenes scene 41069021).
  \textbf{(a)} The scan seen from above with the ceiling removed, and its
  annotated furniture boxes.
  \textbf{(b)} The 10\,cm planning grid: cells blocked by walls or furniture
  (red), and free cells shaded by their clearance cost (orange: next to an
  obstacle, green: far from it).
  \textbf{(c)} Sampled start, box and goal, with the raw A$^*$ path (dashed) and
  the smoothed walk (orange) and carry (green).
  \textbf{(d)} The human--box motion generated along the path by one of the
  HOI generators, shown as SMPL-X snapshots from light (start) to dark (end),
  with the pelvis path (walk orange, carry green).
  \textbf{(e)} Evaluation: pelvis paths of five rollouts of \ours (magenta:
  success, grey: failure) against the planned pelvis path (dashed), their final
  box positions (squares), the 30\,cm goal disc (green), and frames in which a
  robot link penetrates the scan (red).}
  \label{fig:supp_bench_pipeline}
\end{figure*}

\subsection{Scenes}
\label{supp:scene_filter}
Single-room scenes are ARKitScenes~\cite{baruch2021arkitscenes} scans (the 3D
object detection subset), which come with a textured mesh and oriented bounding
boxes of the furniture, but without floor, ceiling or wall labels. We estimate
these from the mesh: the floor and the ceiling are the largest clusters
(DBSCAN on position and normal) among the lowest 15\% and highest 15\% of the
vertices; the mesh is shifted so that the floor lies at $z=0$, and everything
above 0.5\,m below the ceiling is removed. Walls are clusters of the remaining
vertices that are neither floor, ceiling nor furniture, again found by DBSCAN
on position and normal, after removing outliers (\cref{fig:supp_bench_pipeline}a).
Multi-room scenes are HM3D~\cite{ramakrishnan2021hm3d} houses, in which the
start and the goal lie in different rooms.

\subsection{Task sampling and path planning}
\label{supp:pathgen}
\paragraph{Planning grid.}
We rasterize the scene onto a 10\,cm grid (\cref{fig:supp_bench_pipeline}b). A
cell is blocked if it contains a wall vertex or overlaps the footprint of a
furniture or wall box, and free if it lies inside the scan and is not blocked.
Each free cell has a clearance cost of 3 next to a blocked cell, decreasing by 1
per cell of distance down to 1. The grid is not inflated by the body size: the
cost only biases the path toward open space.

\paragraph{Task and path.}
We sample three free cells, the human start, the box and the goal, with
consecutive points at least 2\,m apart, and connect them by A$^*$ on the
8-connected grid, where each step costs its length plus 0.3 times the clearance
cost of the cell it enters. If a leg cannot be connected, the points are
resampled. Each leg is then string-pulled into a shorter polyline by
line-of-sight checks against the blocked cells and rounded into a centripetal
Catmull--Rom curve, keeping the straight segment wherever the curve would cross
a blocked cell (\cref{fig:supp_bench_pipeline}c). The walk is the part from the
start to the box and the carry the part from the box to the goal. In HM3D the
goal is sampled in a different room from the box.
\subsection{HOI generation and retargeting}
\label{supp:hoigen}
\paragraph{Generation.}
The path is the only scene information the generators receive; they do not see
the scene geometry. For HOIFHLI~\cite{wu2025hoifhli}, we generate a human of the
\gone's height (1.32\,m): the path is scaled to the model's human (1.74\,m), and
the unmodified HOIFHLI cascade runs on it, with the box and the action fixed to
its large box and ``lift''. The output is scaled back, so the box is
$\approx$25\,cm wide. For both CHOIS~\cite{li2024chois} and
InfBaGel~\cite{zou2026infbagel}, the HOIFHLI navigation model generates the
walk to the box from the same pelvis waypoints. CHOIS and InfBaGel then
generate the lift, carry and put-down for their respective clips. CHOIS
starts from the last frame of the walk and is conditioned on box waypoints
along the carry path and a fixed text prompt.

\paragraph{Retargeting.}
The generated SMPL-X motion and box trajectory are retargeted to the 29-DoF \gone using the OmniRetarget solver~\cite{yang2025omniretarget} provided in the HoloSOMA repository. This yields the robot's reference motion, consisting of the root pose, joint positions and box pose at 30\,fps. We use the same retargeting procedure for all generators.

\subsection{Selection}
\label{supp:filter}
The benchmark deliberately keeps the flaws of the generated motions (hands that
float or penetrate the box, bodies that cut through furniture, drift from the
path), since executing such plans is what we evaluate. We therefore discard only clips that do not define a valid task: generations or
retargetings that fail, and clips in which the generator fails at the task
itself. These are clips where it does not follow the waypoints (the pelvis
leaves the planned path by more than 30\,cm), moves the box before the pick-up
(the box slides more than 10\,cm before it is lifted) or produces no valid grasp
pose for a box (the hands are placed on top of the box or a pose for grabbing a small object with the fingers rather than for
squeezing a box from both sides).
For analysis, each clip is labeled automatically (without being removed) with
its flaws relative to the plan, \eg a box that slides before the lift, no
release at the goal, a pelvis more than 30\,cm off the path, an uneven or
one-handed grip, or a large lean at the end. \Cref{tab:supp_bench_stats}
summarizes the resulting benchmark.

\begin{table}[t]
  \centering
  \scriptsize
  \setlength{\tabcolsep}{2pt}
  \renewcommand{\arraystretch}{1.08}
  \begin{tabular*}{\columnwidth}{@{\extracolsep{\fill}}lccccc@{}}
    \toprule
    Generator & Scenes (\#) & Clips (share) & Nav.\ (m) & Carry (m) & Length (s) \\
    \midrule
    \multicolumn{6}{@{}l}{\textit{Single-room}} \\
    HOIFHLI  & ARKit (42)  & 43 (12.4\%)  & $2.40\pm1.10$ & $2.67\pm1.16$ & $16.2\pm5.4$ \\
    CHOIS    & ARKit (123) & 179 (51.7\%) & $3.47\pm1.31$ & $3.76\pm1.17$ & $15.0\pm3.5$ \\
    InfBaGel & ARKit (76)  & 76 (22.0\%)  & $2.08\pm1.14$ & $2.64\pm1.59$ & $15.4\pm6.6$ \\
    \midrule
    \multicolumn{6}{@{}l}{\textit{Multi-room}} \\
    HOIFHLI  & HM3D (25)   & 25 (7.2\%)   & $5.74\pm4.25$ & $6.04\pm1.78$ & $23.2\pm8.2$ \\
    InfBaGel & HM3D (14)   & 23 (6.6\%)   & $9.67\pm3.37$ & $10.37\pm3.86$ & $37.1\pm10.3$ \\
    \bottomrule
  \end{tabular*}
  \caption{\textbf{Statistics of \bench.} Nav.: planned pelvis path from the
  start to the lift; Carry: planned box path from the lift to the release, both
  horizontal; mean $\pm$ standard deviation.}
  \label{tab:supp_bench_stats}
\end{table}

\subsection{Simulation and scoring}
\label{supp:bench_eval}
Each clip is evaluated in Isaac Lab with the \gone and a box whose size
(25--30\,cm per side) and mass (0.3--0.7\,kg) are drawn per episode, over 10
repetitions with fixed per-repetition draws, so all methods face identical
episodes. The episode starts at the first frame of the reference and lasts the
clip's length. The robot walks on flat ground: the room is not simulated
physically, so a collision does not stop the robot. Instead, we score scene
collisions afterwards by testing every robot link against the scan mesh and
counting the frames in which a link penetrates it by more than 1\,cm (faces
within 10\,cm of the floor are ignored), which gives Hit
(\cref{sec:bench}). The goal is the final box pose of the reference. The
remaining metrics are computed from the recorded box, pelvis and reference
trajectories as defined in \cref{sec:bench}; \cref{fig:supp_bench_pipeline}e
shows five rollouts of one task.

\section{Baselines}
\label{supp:baselines}

\paragraph{Common protocol.}
All baselines run in our simulation on the same robot (\gone with our hands and
physics), the same boxes and the same episodes of \bench, and are scored by the
same metrics. Each receives the same retargeted generated motion as its reference.
For external methods, we use the released policies, re-implement their networks
and observations exactly, and apply their own PD gains, torque limits and action
scales. To keep the comparison deployable, a baseline may read only what our
policy reads: proprioception, the robot pose from the same drifting odometry
model, the output of the same box estimator, and the plan (the reference and
contact labels derived from it). The box size is known to all methods. Baselines
run without steering, which is specific to \sonic's token space.
\Cref{fig:supp_baselines} compares the methods qualitatively on two scenes; it extends \cref{fig:qual_baselines} of the main paper.

\begin{figure*}
    \centering
    \includegraphics[width=\linewidth]{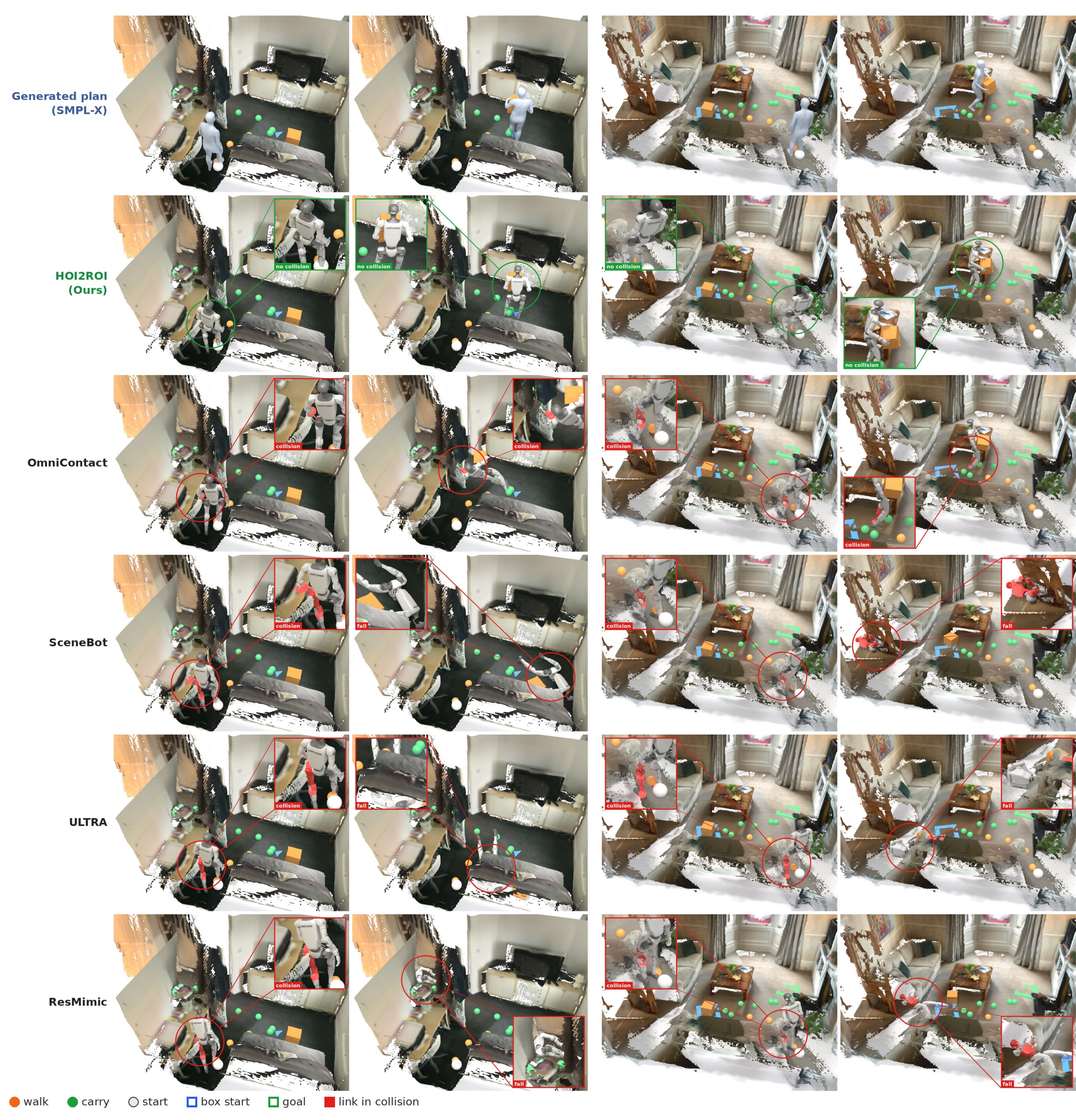}
    \caption{\textbf{Additional qualitative results of scene-aware execution.} Insets magnify the specific in-frame region, red shows collision or fall and green shows no collision. Each column shows one moment from execution trajectories, generated from two different scenes. All methods receive the same human motion plan (first row) for the whole-body box-carrying task from HOIFHLI \cite{wu2025hoifhli}. \ours (second row) produces a collision-free trajectory. Other baselines (from the third row downward: OmniContact \cite{yu2026omnicontact}, SceneBot \cite{chen2026scenebot}, ULTRA \cite{he2026ultra}, ResMimic \cite{zhao2025resmimic}) introduce collision and fall during execution. See \vid{2:23}.}
    \label{fig:supp_baselines}
\end{figure*}

\paragraph{Base reference motion.}
The retargeted generated motion replayed kinematically, without physics. It is
not a controller, but its collision rate (Hit) measures how often the plan itself
penetrates the scene; Fid.\ is zero by definition.

\paragraph{\sonic~\cite{Luo_2026}.}
A general-purpose humanoid motion tracker trained at scale on large human
motion-capture data, which encodes a reference motion into a latent token that
a decoder turns into joint targets. We use the released model, frozen, to track
the generated reference. It neither observes the box nor is it steered, so it
isolates what a strong general tracker achieves on generated HOI motions.

\paragraph{GRAIL~\cite{xie2026grail}.}
GRAIL generates humanoid loco-manipulation data from video world models grounded
in 3D assets and simulation-ready scenes, retargets the resulting human--object
motions to the \gone, and trains \sonic-based tracking policies on them for
object interaction. Its released policy controls a \gone with three-finger
dexterous hands, which does not match our hand configuration, so we evaluate it
on our references but report only tracking metrics (Fid., Hit).

\paragraph{OmniRetarget~\cite{yang2025omniretarget}.}
OmniRetarget is an interaction-preserving retargeting method: it builds an
interaction mesh over the human, the object and the scene, and solves for robot
motions that preserve these spatial and contact relations under hard kinematic
constraints (joint limits, no foot skating, no penetration). Our references
are already retargeted with its released solver, so the baseline evaluates its second part, the
reinforcement-learning tracker trained on the retargeted motions. We train its
released whole-body tracking recipe for box interaction, a single
BeyondMimic-style policy~\cite{liao2025beyondmimic} with its own hyper-parameters,
on the same clean OMOMO dataset we use, without flaw augmentation. Following the paper setup; we take the best checkpoint on the training clips.
As in the paper, the policy does not observe the box: the interaction is
encoded only in the reference it tracks.

\paragraph{ResMimic~\cite{zhao2025resmimic}.}
ResMimic learns loco-manipulation as a residual on top of a frozen general
motion-tracking policy: the base policy tracks the human motion, and a residual
policy that additionally observes the object corrects its actions for precise
interaction, trained with object-tracking and contact rewards. We train the
residual with the authors' released code on the same OMOMO box clips we use,
on top of their released base policy; the object pose comes from our box
estimator.

\paragraph{ULTRA~\cite{he2026ultra}.}
ULTRA is a unified loco-manipulation controller trained by teacher--student
distillation: a privileged teacher tracks dense references, including object
state and a human--object interaction graph, and a transformer student learns
to act from partial, multimodal inputs. Only the teacher has released weights,
so we use it, with every body and object state taken from our odometry and box
estimator instead of the simulator, and contact flags from the plan's labels.

\paragraph{OmniContact~\cite{yu2026omnicontact}.}
OmniContact represents interaction by a \emph{contact flow}: the trajectories of
a few key bodies together with binary contact signals over time. A low-level
policy (CF-Track) learns a library of loco-manipulation skills from this
representation, which a high-level module chains into longer tasks. We use the
released CF-Track policy and derive the contact flow from the generated
reference (five key bodies over the next 11 frames, with contact flags), relative
to the odometry pose, with the box from our estimator.

\paragraph{SceneBot~\cite{chen2026scenebot}.}
SceneBot is a whole-body tracker prompted with per-link binary contact labels in
addition to the reference motion, so that desired contacts with the scene are
explicit; it is trained on contact-rich data whose scenes are reconstructed from
human motion. We use the released policy with contact labels derived from the
generated reference. It does not observe the box, and its pelvis pose comes from
our odometry.

\section{Implementation Details}
\label{supp:impl}

\subsection{Online latent steering}
\label{supp:steering}

\paragraph{Calibration of $\mathbf{A}$ and $\mathbf{A}'$.}
We calibrate one steering basis for each policy $S$ and $S'$ from interventional rollouts on OMOMO and HOIHFLI walk-up clips, excluding all evaluation rooms.
For each trial $i$, we add a random push $\mathbf{u}_i\sim\mathcal{N}(\mathbf{0},\mathbf{I}_{64})$, rescaled to $\|\mathbf{u}_i\|=\rho$ with $\rho{=}0.25$, to the post-quantizer motion token and hold it for $3\,\mathrm{s}$.
The response $\mathbf{d}_i\in\mathbb{R}^{2}$ is the resulting pelvis offset in cm along the frontal and lateral axes, relative to the matched unpushed rollout.
Stacking $\{\mathbf{u}_i\}$ and $\{\mathbf{d}_i\}$ as rows of $\mathbf{U}$ and $\mathbf{D}$, ridge regression with $\lambda{=}1$ yields $\mathbf{M}$ and $\mathbf{A}=(\mathbf{M}^{+})^{\top}$ as in Sec. 3.3.
Held-out $R^{2}$ is modest ($\sim$0.1--0.2), yet the closed loop in \cref{alg:steering} is stable. 

\paragraph{Online loop.}
At $50\,\mathrm{Hz}$ we form a command $\mathbf{v}_{t}=(v_{\mathrm{f}},v_{\mathrm{l}})$ and inject $\Delta\mathbf{z}_{t}=\mathbf{v}_{t}^{\top}\mathbf{A}$ or $\mathbf{A}'$ into the token. The reference motion is never edited.
Plan tracking uses $\mathbf{e}^{\mathrm{plan}}_{t}=\hat{\mathbf{p}}_{t}-\mathbf{p}_{t}$ in the plan heading frame, with proportional gain $k{=}160\,\mathrm{m}^{-1}$ and per-axis clip $v_{\max}{=}15\,\mathrm{cm}$.
Avoidance reads a 2D distance field $D$ in a frontal cone about the plan heading, where $D$ is the scene ESDF in simulation and a local map from onboard LiDAR on the robot. Here $c_{t}$ is the forward clearance and $\sigma_{t}\in\{+1,-1,0\}$ points to the freer lateral side, with $0$ on a tie.
If $c_{t}<c_{0}$ with $c_{0}{=}0.4\,\mathrm{m}$, we keep $v_{\mathrm{f}}$ from the plan and blend only the lateral channel toward a side push of magnitude $P{=}40$ in units of $\mathbf{v}$ with weight $\alpha_{t}=1-\tfrac12\max(0,1-c_{t}/c_{0})\in[0.5,1]$.

\begin{algorithm}[t]
\caption{Online latent steering}
\label{alg:steering}
\begin{algorithmic}[1]
\Require Basis $\mathbf{A}$ or $\mathbf{A}'$, plan pelvis $\hat{\mathbf{p}}$, heading $\hat{\psi}$, field $D$
\Require Gain $k$, clip $v_{\max}$, clearance $c_{0}$, side push $P$
\For{each control step $t$}
  \State $\mathbf{e}_{t}\leftarrow R(-\hat{\psi}_{t})(\hat{\mathbf{p}}_{t}-\mathbf{p}_{t})$
  \State $\mathbf{v}_{t}\leftarrow\mathrm{clip}(k\,\mathbf{e}_{t},\,v_{\max})$
  \State Read $c_{t}$, $\sigma_{t}$ from $D$ in the frontal cone about $\hat{\psi}_{t}$
  \If{$c_{t}<c_{0}$ \textbf{and} avoidance is active}
    \State $\alpha_{t}\leftarrow 1-\tfrac12\max(0,1-c_{t}/c_{0})$
    \State $v_{\mathrm{l}}\leftarrow\alpha_{t}\,v_{\mathrm{l}}+(1-\alpha_{t})\,\sigma_{t} P$
    \Comment{$v_{\mathrm{f}}$ unchanged}
  \EndIf
  \State $\mathbf{z}_{t}\leftarrow\mathbf{z}_{t}+\mathbf{v}_{t}^{\top}\mathbf{A}$
  \State $\mathbf{a}_{t}\leftarrow\mathrm{Decoder}(\mathbf{s}_{t},\mathbf{z}_{t},\mathbf{o}_{t})$
\EndFor
\end{algorithmic}
\end{algorithm}
\cref{fig:supp_plan_matching} shows further examples of plan matching and obstacle avoidance, complementing \cref{fig:qual_steer}.

\begin{figure*}
    \centering
    \includegraphics[width=\linewidth]{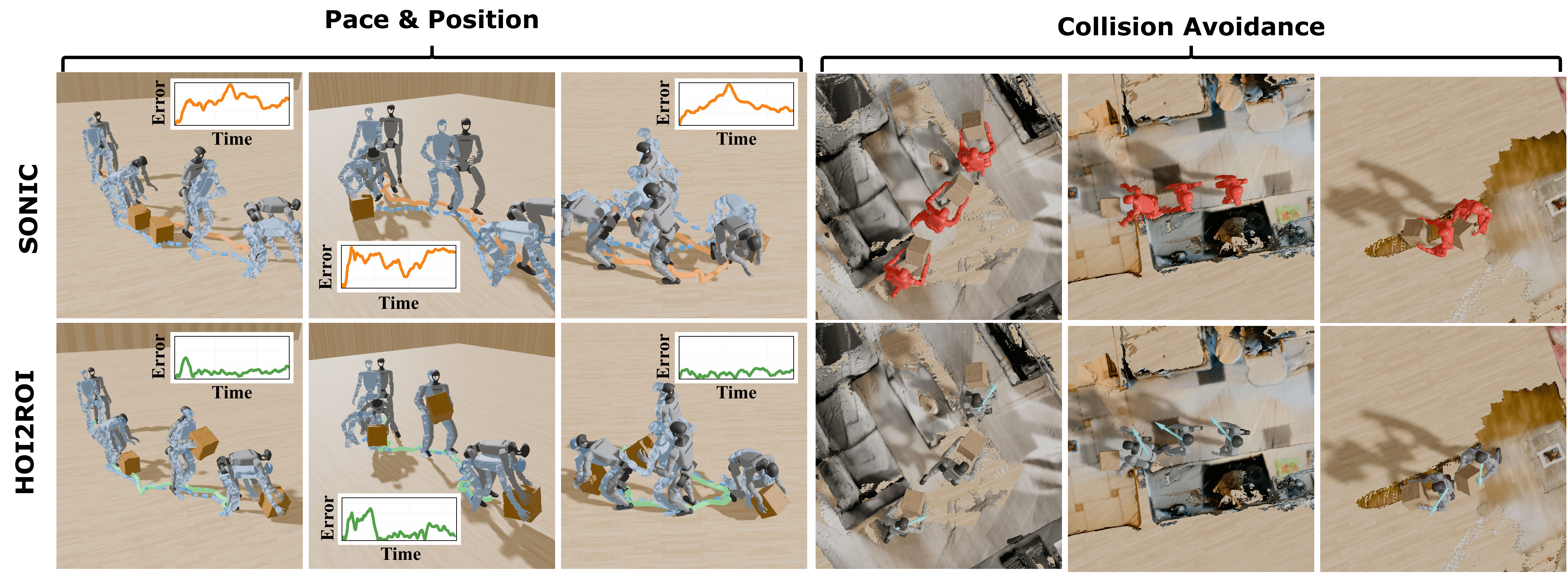}
    \caption{\textbf{Additional qualitative results of online latent steering.} Unsteered \sonic~\cite{Luo_2026} (top) compared with \ours (bottom). \textbf{Left (pace \& position):} Insets plot the tracking error over time. Open-loop \sonic drifts from the plan (orange) with growing error, reaching the box late and missing the grasp, whereas latent token shifts keep \ours on the plan (green) with low error for clean pickups. \textbf{Right (collision avoidance):} Top-down views in scanned scenes. Unsteered \sonic collides with furniture (red), while \ours pushes sideways via token shifts (cyan arrows) to keep clearance. See \vid{1:43} (plan matching) and \vid{1:58} (avoidance).}
    \label{fig:supp_plan_matching}
\end{figure*}

\subsection{Flaw-aware training augmentation}
\label{supp:augmentation}
The flaw model of \cref{sec:augmentation} corrupts only the \emph{actor
reference}, the part of the reference that $\mathcal{S}'$ reads; the clean
reference used for the critic, the rewards and the resets is never changed. We
corrupt the references offline: each flawed copy is a fixed training pair, so a
clip and its flaw stay the same for the whole episode, as in a generated plan.
Of the 3{,}379 training pairs (\cref{supp:training}), 648 are clean, 648 carry
a box flaw and 2{,}083 carry a hand flaw, and clean and flawed pairs are drawn
with equal probability during training.

\paragraph{Box flaws.}
The future object poses $\hat{\mathbf{O}}_{t:t+H}$ of the actor reference are
displaced by a random SE(3) transformation, with separate draws before and
after the pick-up, and the box size is randomly scaled by a factor in
$[0.5, 1.5]$. The robot motion of the reference is left unchanged, so the
planned box floats, sinks, or is misplaced relative to the planned hands, as
when a generator places the box incorrectly (\cref{fig:supp_aug_examples}, top).

\paragraph{Hand flaws.}
The wrists of the actor reference $\hat{\mathbf{m}}_{t:t+H}$ are moved relative
to the box around the grasp, by up to 8\,cm (a third of the box) and
30$^\circ$. After each corruption, the arm joints of the reference are
recomputed by inverse kinematics so that the moved wrist is reached with a
plausible arm posture; a corrupted reference is kept only if the inverse
kinematics converges (\cref{fig:supp_aug_examples}, middle and bottom). The rest of the body
motion and the box are left unchanged, so the reference grasp penetrates,
misses, or sits on the box while the box itself is where the policy should
grasp it.

\begin{figure*}[t]
\centering
\includegraphics[width=\linewidth]{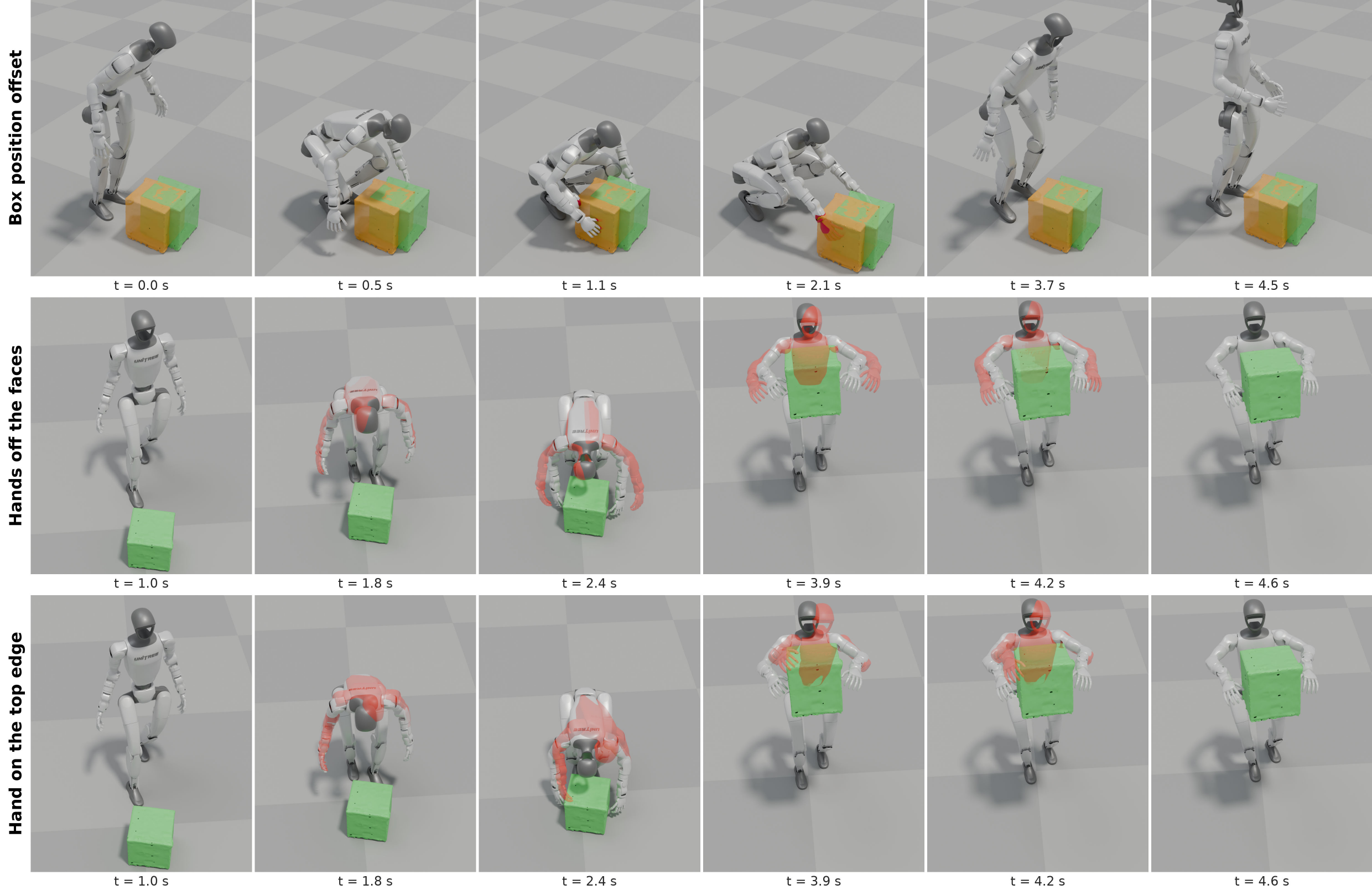}
\caption{\textbf{Examples of reference augmentation from the training corpus.} Each row is one training row shown over time (left to right). Solid robot and green box: the clean reference used for the critic. Red ghost and orange box: the corrupted reference given to the policy as input, drawn only where it differs from the clean one. Top: box position offset is shifted by 8.2\,cm. Middle: both hands placed about 11\,cm off the box faces. Bottom: one hand moved onto the top edge of the box.}
\label{fig:supp_aug_examples}
\end{figure*}

\subsection{Metrics}
\label{supp:metrics}
We report every metric below in percent.
For each scene type (single-room, multi-room), per-episode scores are averaged within each of the 10 repetitions and then over the repetitions.
Let $\mathbf{b}_t$ be the executed box position at frame $t=1,\ldots,T$ and $\mathbf{g}$ the goal, the final box pose of the reference.
The box--goal distance at the first and last frame is
\begin{equation}
d_{\mathrm{init}} = \|\mathbf{b}_1 - \mathbf{g}\|_2,
\qquad
d_{\mathrm{final}} = \|\mathbf{b}_T - \mathbf{g}\|_2.
\end{equation}

\paragraph{Pick.}
An episode counts as a pickup if the box starts on the floor and is then held in the air for 15 consecutive frames.
During this window the box stays at least $h^{\star}$ above the floor, a wrist touches it (force $>1$\,N on at least one frame), and the robot stays upright (pelvis at most 15\,cm below the reference).
The lift threshold $h^{\star}=\min(0.30,\,0.5\,h_{\mathrm{ref}})$\,m adapts to the lift height $h_{\mathrm{ref}}$ of the plan.
\textbf{Pick} score is the fraction of episodes with a pickup.

\paragraph{$\le$30\,cm and $\le$10\,cm.}
An episode succeeds at threshold $\tau\in\{30,10\}$\,cm if
\begin{equation}
\mathrm{pickup} \wedge \mathrm{released} \wedge d_{\mathrm{final}}\le\tau .
\end{equation}
The box is released if no body pushes it with more than 1\,N over the last 15 frames and its bottom ends within 3\,cm of the floor; a box still sliding on the floor counts as released.

\paragraph{Prog.}
Progress is zero unless the box was picked up.
An episode with $d_{\mathrm{init}}<5\,\mathrm{cm}$ is excluded, because the box already starts at the goal.
\begin{equation}
\mathrm{Prog}_e =
\begin{cases}
\operatorname{clip}\!\left(
1 - d_{\mathrm{final}}/d_{\mathrm{init}},\, 0,\, 1
\right)
& \text{if pickup}, \\
0 & \text{otherwise}.
\end{cases}
\end{equation}

\paragraph{Hit.}
After the rollout we test every \gone link against the scan.
Triangles with a vertex below 10\,cm are removed first, so contact with the floor is not a hit.
A frame is a hit when the deepest link penetrates the remaining mesh by more than 1\,cm.
If $d_t$ is the maximum penetration depth at frame $t$,
\begin{equation}
\mathrm{Hit}
= \frac{100}{T}\sum_t \mathbbm{1}[d_t > 1\,\text{cm}].
\end{equation}

\paragraph{Fid.}

Fid.\ measures how closely the simulated pelvis follows the reference pelvis.
Let $\mathbf{p}_t$ and $\mathbf{p}^{\mathrm{ref}}_t$ be the simulated and reference pelvis positions at frame $t$.
The tracking error $e_t$ and the distance $\Delta d_t$ that the reference pelvis moves from frame $t-1$ to $t$ are
\begin{equation}
e_t = \|\mathbf{p}_t-\mathbf{p}^{\mathrm{ref}}_t\|_2,
\qquad
\Delta d_t = \|\mathbf{p}^{\mathrm{ref}}_t-\mathbf{p}^{\mathrm{ref}}_{t-1}\|_2,
\end{equation}
where $\Delta d_t$ is measured on the floor, ignoring height.
We average the error over the episode, weighting each frame by $\Delta d_t$ so that frames in which the reference walks count more than frames in which it stands still:
\begin{equation}
E^{\mathrm{pos}} =
\frac{\sum_{t} \Delta d_t\, e_t}{\sum_{t} \Delta d_t}.
\label{eq:fid}
\end{equation}
Fid.\ is reported in metres; lower is better.

\section{Real-World Experiment Setup and Results}
\label{supp:real}

This section details the real-world evaluation summarized in \cref{sec:real}: the
hardware (\cref{supp:real_hw}), how each scene is reconstructed and registered to
the robot's LiDAR map (\cref{supp:real_scene}), how the robot localizes itself and
the box (\cref{supp:real_loc}), how a task is planned and executed
(\cref{supp:real_plan}), the trial protocol and per-task results
(\cref{supp:real_protocol}), how repeated runs of a task vary
(\cref{supp:real_runs}), and qualitative results, including additional
experiments beyond the scored tasks (\cref{supp:real_qual}).
\Cref{fig:supp_real_setup} illustrates each step, and the supplementary video
shows the real-world experiments (\vid{2:38}--5:43).

\begin{figure*}[t]
  \centering
  \includegraphics[width=\textwidth]{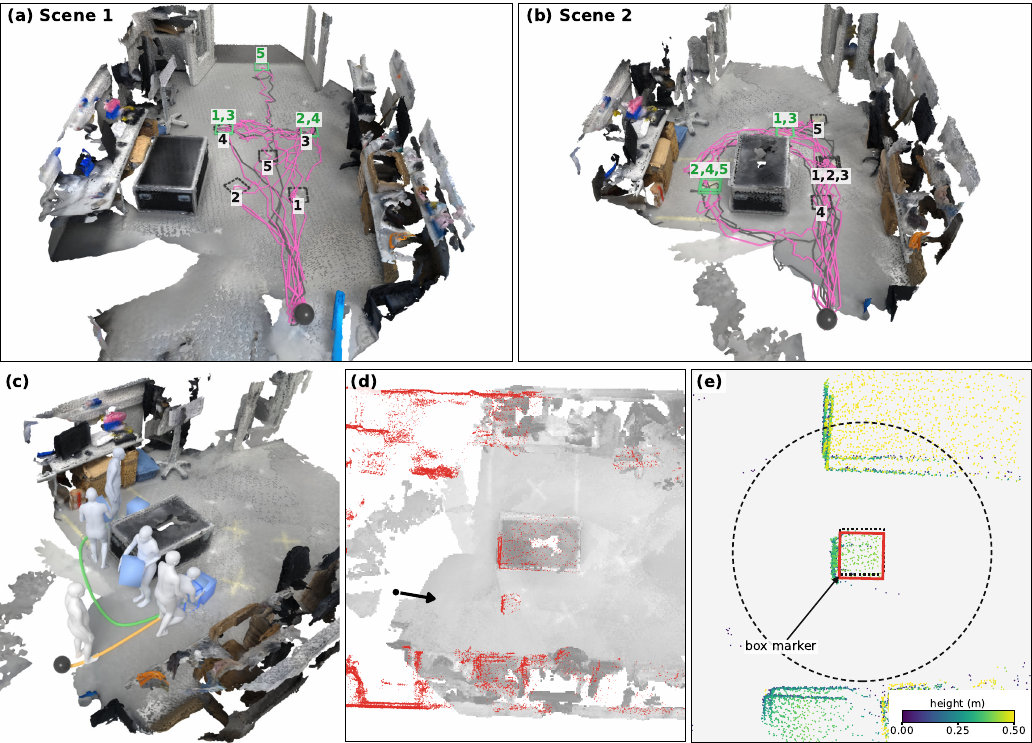}
  \caption{\textbf{Real-world setup.}
  \textbf{(a, b)} Oblique views of the two reconstructed scenes with the
  evaluated tasks: box marker (dotted black footprint, numbered below) and goal
  position (green, numbered above; shared positions carry several numbers). Lines on the floor are the LiDAR
  paths of up to two trials per task (magenta: success, black: failure); the black
  sphere is the start position.
  \textbf{(c)} One planned task in scene~2: the human--box motion that
  HOIFHLI~\cite{wu2025hoifhli} generates along the walk (orange) and carry
  (green) route, shown as SMPL-X snapshots from white (start) to light blue
  (put-down), with the measured box (blue wireframe).
  \textbf{(d)} Localization at planning time: the 3\,s standing LiDAR scan (red)
  registered to the scene (ICP fitness 0.92, RMSE 2.6\,cm); the arrow is the
  estimated robot pose.
  \textbf{(e)} LiDAR box measurement for the same trial: points within 0.8\,m of the
  box marker (dotted, with its search disc dashed) coloured by height, and the
  fitted box (red). Only the two faces toward the robot are visible.
  A real trial from start to pickup is shown in \vid{2:41}.}
  \label{fig:supp_real_setup}
\end{figure*}

\subsection{Hardware}
\label{supp:real_hw}
We use a \gone (29 actuated joints) with its built-in Livox Mid-360 LiDAR as the
only exteroceptive sensor; no camera is used for perception. The control policy,
the box estimator and the planner run on an external PC (one RTX 4080)
connected to the robot by Ethernet. The policy runs at 50\,Hz with TensorRT;
both the released \sonic $\mathcal{S}$ and the fine-tuned $\mathcal{S}'$ are
evaluated at every step (about 0.3\,ms). The object is a plastic box of
$0.27\times0.28\times0.40$\, weights 0.75kg. For safety, a gantry follows the
robot with slack in the rope, and an operator can switch the robot to a passive
mode at any time. A static webcam (Logitech C930e) records each trial for
documentation only.

\subsection{Scene reconstruction and registration}
\label{supp:real_scene}
\paragraph{Reconstruction.}
Each scene is reconstructed from a hand-held video walk-through recorded with
the same webcam (30\,fps). We keep the sharpest of every three frames
($\approx$10\,fps, $\approx$1.4k frames), estimate camera poses with
MapAnything~\cite{keetha2025mapanything} initialized from COLMAP
features~\cite{schoenberger2016sfm}, refine them by bundle adjustment, and fuse
the dense point maps of $\pi^3$~\cite{wang2025pi3} after confidence and
multi-view consistency checks. The fused points are meshed (1.5M triangles).
The whole pipeline runs offline in about 15\,min per scene.

\paragraph{Registration to the LiDAR map.}
The reconstruction has arbitrary scale, orientation and origin. We register it
to a LiDAR reference map of the room recorded by the robot (FAST-LIO2~\cite{xu2022fastlio2}
maps from earlier runs, merged by ICP) with a similarity transform: we level the
reconstruction on its floor plane, search scale, yaw and translation coarsely by
correlating horizontal wall slices (0.3--1.8\,m above the floor), and refine
with scaled ICP. The room frame is the robot's start frame of an anchor run
(origin on the floor under the pelvis, $x$ forward, $z$ up). In this frame the
reconstruction lies within a median of 4.7\,cm of the LiDAR map (scene~2). The
registered reconstruction serves as the scene for the HOI generator, for route
planning and collision checks, and for specifying tasks; the LiDAR reference
serves for localization (\cref{supp:real_loc}).

\paragraph{Scenes and tasks.}
The two scenes are two furniture arrangements of a $\approx$8$\times$5\,m
laboratory room (\cref{fig:supp_real_setup}a,b). Initial and goal box positions
are marked on the floor and selected once on the top view of the reconstruction;
together they define a task. Initial positions are 1.7--4.4\,m from the robot's
start position, and the planned routes are 3.8--7.8\,m long (median 5.2\,m).

\subsection{Localization and box estimation}
\label{supp:real_loc}
\paragraph{Robot localization.}
FAST-LIO2~\cite{xu2022fastlio2} provides the LiDAR pose online. The pelvis pose
combines its position and heading with the IMU tilt and the forward kinematics
from the LiDAR mount to the pelvis. At planning time, the robot stands still,
records a 3\,s scan and registers it to the LiDAR reference by ICP, refined on
regions that do not move (walls, heavy furniture), which gives the transform from
the SLAM map to the room frame (\cref{fig:supp_real_setup}d). A trial proceeds
only if the ICP fitness is at least 0.8; over all scored trials, the median
fitness is 0.90 and the RMSE 2.6\,cm. The robot thus does not need to start at
an exact pose.

\paragraph{Box estimation.}
The task's initial box position is mapped into the robot frame through this
transform. Among the LiDAR points within 0.8\,m of it, we fit a cuboid of the
known box size to the segment above the floor (\cref{fig:supp_real_setup}e),
which gives the box position and yaw (fit RMSE $\approx$1\,cm). During execution,
the box is refitted every second while the initial position is in the LiDAR's
view; a refit is merged into the running estimate only if it lies within
10\,cm and 15$^\circ$ of it, and the estimate is frozen at the grasp.
This
estimate, expressed relative to the pelvis, is the estimated object pose
$\tilde{\mathbf{O}}_t$ in the object input of $\mathcal{S}'$
(\cref{sec:interaction}). Since the LiDAR cannot see the box at close range and
only observes the faces toward the robot, this estimate carries errors of a few
centimetres, which the flaw-aware training is meant to absorb.

\subsection{Planning and execution}
\label{supp:real_plan}
\paragraph{Planning.}
With the box measured, we plan collision-free waypoints on the reconstruction
(\cref{fig:supp_real_setup}c): a walk that arrives square to the box face toward
the robot, and a carry to the goal position, keeping at least 0.3\,m from the
furniture. HOIFHLI~\cite{wu2025hoifhli} generates the human--object motion along
these waypoints, with the wrists placed on the centres of the two side faces of
the box. The generator is used as is, with its 25\,cm template box; the
retargeted motion is the robot's reference. A plan is accepted if the generated
box lies within 2.5\,cm of the measured box, the reference pelvis keeps at least
0.25\,m from the furniture, and the generated put-down lies within a few
centimetres of the goal; otherwise we re-sample the generator with a new seed.
Planning takes a median of 3.4\,min (2.3--7.3\,min) while the robot stands.

\paragraph{Execution.}
The released \sonic $\mathcal{S}$ tracks the reference until the robot approaches
the box, where the gate hands control to $\mathcal{S}'$
(\cref{sec:interaction}). The object input is active only while the reference
plays and all inputs are fresh (odometry within 0.3\,s); otherwise control
falls back to $\mathcal{S}$. Online plan steering (\cref{sec:steering}) uses the
LiDAR pelvis pose and stays on from the start of the reference until 1\,s after
the planned lift. In 10 of the 60 scored trials, we additionally enabled
LiDAR obstacle avoidance, which checks the frontal cone directly in the
onboard scan.

\subsection{Trial protocol and per-task results}
\label{supp:real_protocol}
We mark on the floor the robot's start position, shared by all tasks of a
scene, and the initial and goal box positions of every task. Before each
trial, the robot is placed on the start marker and the box on its initial
marker, so that repeated trials of the same task start from the same
configuration, up to the accuracy of the manual placement
(\cref{supp:real_runs}). The goal marker in turn makes the delivery error
measurable directly on the floor. The robot localizes, measures the box and plans; once the
plan is accepted, the operator starts the reference and the robot executes it
without intervention. The operator then scores the trial as a success if the
robot lifts the box and holds it in a sustained lift, and as a failure otherwise.
For successful trials, we measure the delivery error, the horizontal distance
between the centre of the put-down box and the goal marker, measured on the
floor after the trial. Trials aborted before
execution (\eg localization or planning failures, or operator aborts for safety
or hardware reasons) are not counted. The position error is the horizontal
distance between the robot's pelvis (LiDAR) and the reference pelvis while the
reference plays, weighted by the reference path length as in simulation.
\sonic is evaluated on the same tasks, tracking the same reference motions
without object input or steering.
In \vid{3:21}, \sonic fails on two of these plans: it closes its
hands beside the box or knocks it over, and walks on without it.

\Cref{tab:supp_real_tasks} lists the scored trials per task.

\begin{table}[t]
  \centering
  \scriptsize
  \setlength{\tabcolsep}{5pt}
  \begin{tabular}{cc cc c}
    \toprule
    Scene & Task & Trials & Pick-ups & Deliv.\ err.\,(cm) \\
    1 & 1 & 6 & 6 & 13.0 \\
    1 & 2 & 6 & 6 & 15.3 \\
    1 & 3 & 6 & 5 & 33.7 \\
    1 & 4 & 6 & 4 & 13.2 \\
    1 & 5 & 6 & 5 & 15.5 \\
    \midrule
    2 & 1 & 6 & 6 & 18.0 \\
    2 & 2 & 6 & 6 & 18.8 \\
    2 & 3 & 6 & 6 & 14.5 \\
    2 & 4 & 6 & 5 & 14.7 \\
    2 & 5 & 6 & 4 & 21.5 \\
    \midrule
    \multicolumn{2}{c}{Total} & 60 & 53 & 17.8 \\
    \bottomrule
  \end{tabular}
  \caption{\textbf{Per-task real-world results of \ours.} Task numbers as in
  \cref{fig:supp_real_setup}a,b. Delivery error: mean over the successful trials.}
  \label{tab:supp_real_tasks}
\end{table}

\subsection{Run-to-run variation}
\label{supp:real_runs}
Repeated trials of a task are not identical. The robot is placed only
approximately at the start, and the box is placed by hand on its marker, while
the task itself (the box marker and the goal) is fixed. Because the robot
localizes itself and measures the box at the start of every trial
(\cref{supp:real_loc}), each trial is planned from its own start pose and its
own box pose, so the reference motion differs between trials.
\Cref{fig:supp_real_runs} and \cref{tab:supp_real_runs} show this for one task
(scene~2, task~1), using its first five runs, all successful.

The start pelvis pose varies by 13\,cm along and 7\,cm across the heading, and
by 14$^\circ$ in yaw (\cref{fig:supp_real_runs}b). The box measured at planning
lies 6--13\,cm (mean 9\,cm) from the box marker, within the 0.8\,m search disc, and
its yaw varies by 10$^\circ$ (\cref{fig:supp_real_runs}c); this spread
combines the hand placement and the localization error. While the robot
approaches, new LiDAR refits are merged into the estimate; by the grasp,
they move it by at most 2.4\,cm (mean 1.6\,cm) and 3.0$^\circ$ (mean
1.2$^\circ$), so the estimate made at planning is already close to the final
one. The delivery error varies from 3 to 20\,cm.
All five runs succeed despite these variations. This suggests that the system
is applicable and robust in practical deployment: the task is specified once,
on the reconstruction, and the robot neither needs to start at an exact pose
nor needs the box at an exact position, since each run re-plans from what it
measures and the policy absorbs the remaining errors of a few centimetres.

\begin{figure*}[t]
  \centering
  \includegraphics[width=\textwidth]{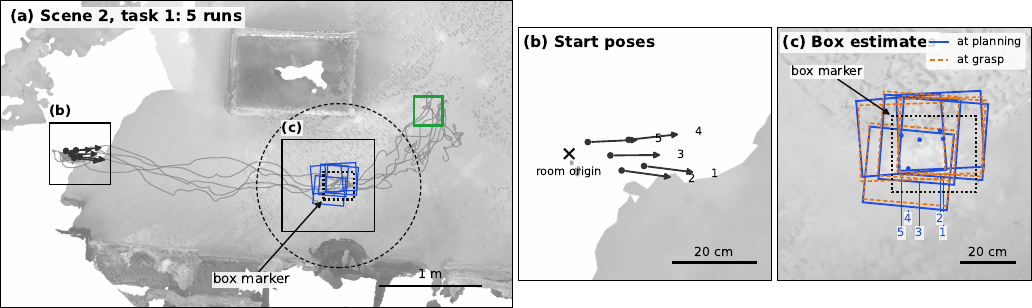}
  \caption{\textbf{Run-to-run variation of one task} (scene~2, task~1, 5 runs).
  \textbf{(a)} LiDAR paths of all runs (grey), start poses (arrows), the
  task's box marker (dotted footprint, with pointer) and the 0.8\,m search
  disc around it, the box measured at planning in each run (blue), and the
  goal (green). Black frames mark the zooms.
  \textbf{(b)} Start pelvis poses in the room frame, numbered by run.
  \textbf{(c)} Box estimates: the box marker of the task (dotted), and per run the box measured at
  planning (blue, numbered) and the estimate frozen at the grasp (orange,
  dashed).}
  \label{fig:supp_real_runs}
\end{figure*}

\begin{table}[t]
  \centering
  \scriptsize
  \setlength{\tabcolsep}{2.4pt}
  \begin{tabular}{c ccc ccc cc c c}
    \toprule
    & \multicolumn{3}{c}{Start pose} & \multicolumn{3}{c}{Box $-$ marker} &
      \multicolumn{2}{c}{Grasp $-$ plan} & & Deliv. \\
    \cmidrule(lr){2-4}\cmidrule(lr){5-7}\cmidrule(lr){8-9}
    Run & $x$ & $y$ & yaw & $\Delta x$ & $\Delta y$ & yaw & pos. & yaw & Refits & err. \\
    \midrule
    1 & 17.7 & $-$2.9 & $-$7.2 & 3.2 & 5.4 & $-$4.4 & 1.2 & 1.0 & 193 & 3 \\
    2 & 12.4 & $-$4.0 & $-$7.7 & 2.2 & 8.2 & 2.7 & 1.9 & 1.3 & 153 & 20 \\
    3 & 9.8 & $-$0.4 & 0.5 & $-$5.2 & 5.1 & $-$4.5 & 1.3 & 0.3 & 204 & 8 \\
    4 & 14.1 & 3.3 & 6.4 & $-$9.1 & $-$5.1 & $-$5.5 & 1.3 & 0.6 & 227 & 20 \\
    5 & 4.4 & 2.8 & 2.6 & $-$11.6 & 6.6 & 4.8 & 2.4 & 3.0 & 145 & 12 \\
    \bottomrule
  \end{tabular}
  \caption{\textbf{Per-run poses of scene~2, task~1.} Start: pelvis pose in the
  room frame at planning (cm, $^\circ$). Box $-$ marker: box measured at planning
  relative to the box marker (cm; yaw in $^\circ$, modulo 90$^\circ$). Grasp $-$ plan:
  change of the box estimate between planning and the grasp (cm, $^\circ$).
  Refits: LiDAR refits merged during the approach. Deliv.\ err.: delivery
  error (cm).}
  \label{tab:supp_real_runs}
\end{table}

\subsection{Qualitative results and additional experiments}
\label{supp:real_qual}
\paragraph{Plan and execution.}
\Cref{fig:supp_real_plan_exec} compares the generated plan with its execution
for one task of each scene. Each column shows the same instant: the frame of
the reference motion the robot was tracking, and the webcam frame at that time.
The robot follows the walk, grasp, lift and carry of the plan and puts the box
down 15\,cm and 3\,cm from the goal. Both trials are shown next to their
plans in \vid{3:33}. \Cref{fig:supp_real_more} shows three more successful trials
of other tasks in both scenes; \vid{3:52} shows six.

\paragraph{Different objects.}
Although the policy is trained only with a 0.5\,kg box, the same policy also
picks up and carries objects of other shapes and weights
(\cref{fig:supp_real_objects}): two trash bins of 0.2 and 0.75\,kg, a 1.4\,kg
carton and two stacked plastic boxes of 2.5\,kg in total. These trials are not
part of the scored evaluation (\vid{5:23}).

\paragraph{Multi-room task.}
To test longer routes, we reconstruct a second space that spans the laboratory,
a corridor and an adjacent room, and plan one task across it, about 12\,m long
(\cref{fig:supp_real_multiroom}). The robot picks up the box in the
laboratory, turns through the door, follows the corridor into the second room
and delivers the box 30\,cm from the goal (\vid{4:13}).

\paragraph{Narrow office with a LiDAR-only map.}
In a narrow office, we skip the reconstruction and plan directly in the LiDAR
point-cloud map (\cref{fig:supp_real_narrow}). The sparse map gives the
generator a poor view of the walls, and the generated motion clips the wall at
the door and in the room (\cref{fig:supp_real_narrow}c,d). Avoidance steering
keeps the robot clear of the walls, so it passes the door without contact and
delivers the box 20\,cm from the goal (\vid{4:43}).

\paragraph{Online obstacle avoidance.}
In \cref{fig:supp_real_avoid}, an operator places boxes on the planned route
while the robot walks. The obstacles are absent from the map and the plan, so
the robot perceives them only in its onboard LiDAR scan, which the avoidance
steering reads (\cref{supp:real_plan}). The robot walks around a single box,
around two boxes placed in turn, and around a stack of boxes while carrying its
own box, and then continues its task (\vid{5:04}).

\begin{figure*}[t]
  \centering
  \includegraphics[width=\textwidth]{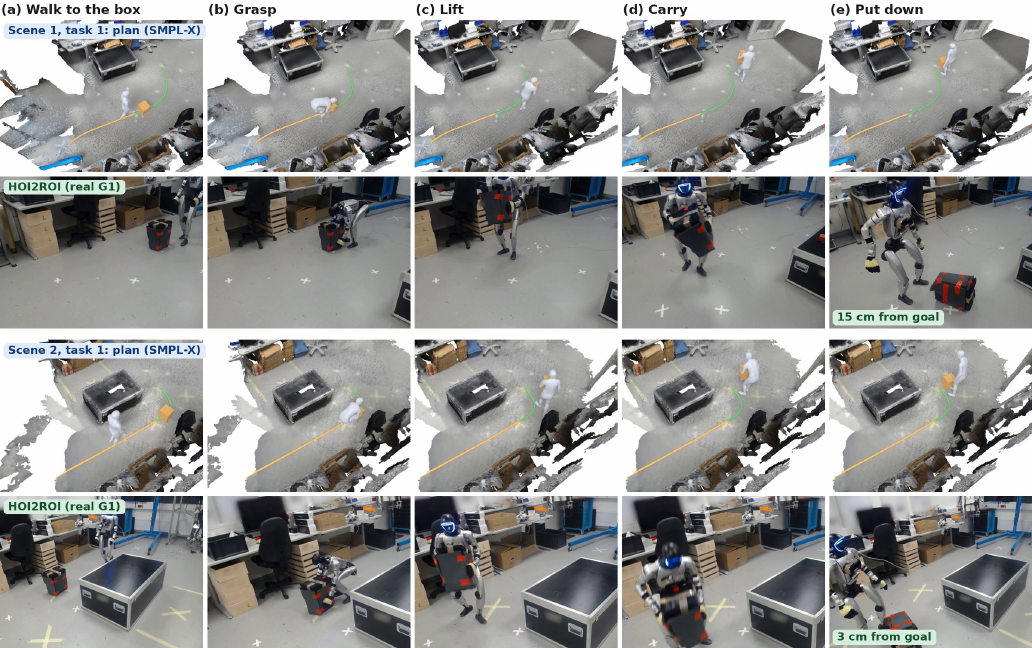}
  \caption{\textbf{Generated plan and real execution} for task~1 of each scene.
  Rows 1 and 3: the HOIFHLI motion (SMPL-X) in the reconstructed scene, with the
  planned walk (orange) and carry (green) routes. Rows 2 and 4: webcam frames of
  \ours on the \gone at the same instants. The badges give the delivery error.
  See \vid{3:33}.}
  \label{fig:supp_real_plan_exec}
\end{figure*}

\begin{figure*}[t]
  \centering
  \includegraphics[width=\textwidth]{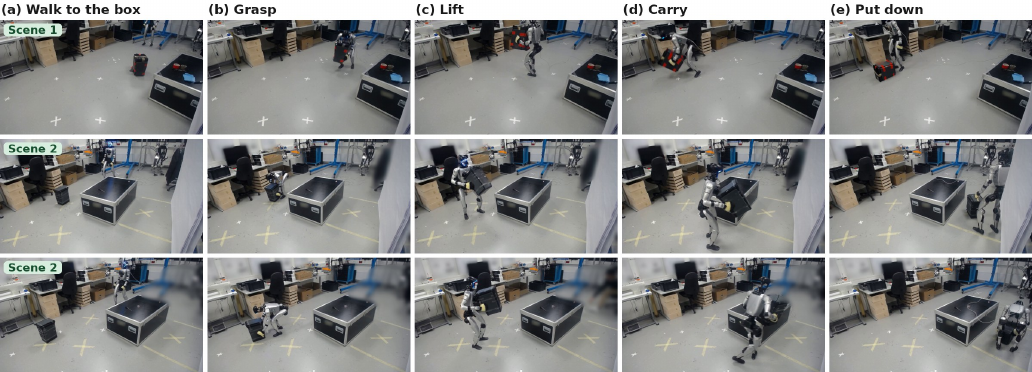}
  \caption{\textbf{More successful real-world trials} of three other tasks
  (one per row), from the webcam. See \vid{3:52}.}
  \label{fig:supp_real_more}
\end{figure*}

\begin{figure*}[t]
  \centering
  \includegraphics[width=\textwidth]{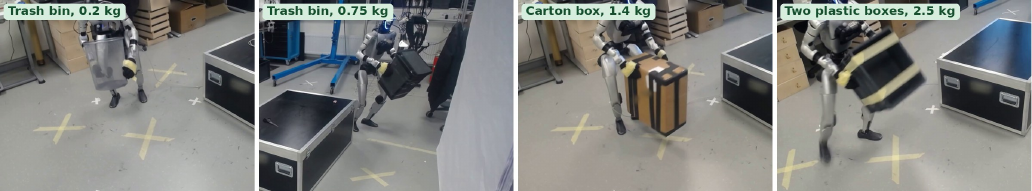}
  \caption{\textbf{Different objects.} The same policy, trained with a 0.5\,kg
  box, picks up and carries objects of other shapes and weights. See \vid{5:23}.}
  \label{fig:supp_real_objects}
\end{figure*}

\begin{figure*}[t]
  \centering
  \includegraphics[width=\textwidth]{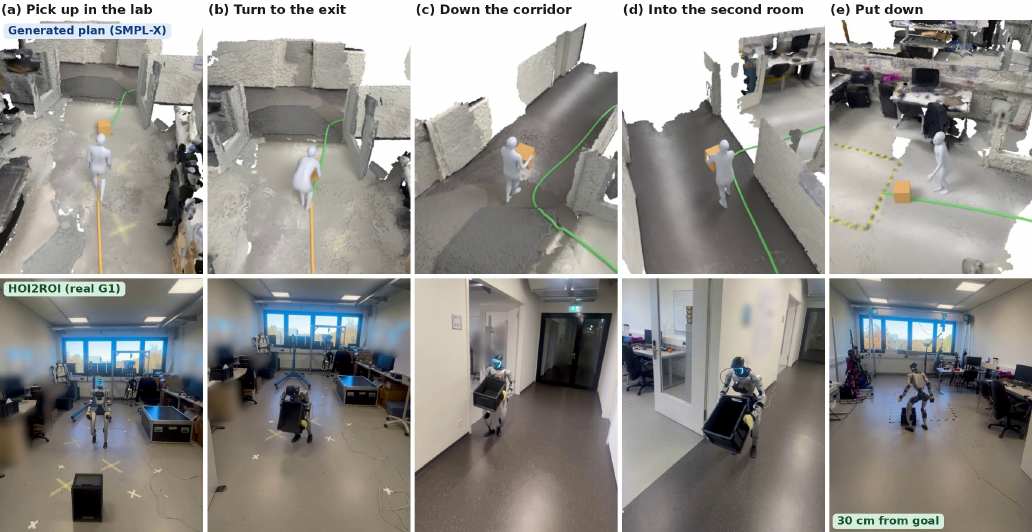}
  \caption{\textbf{Multi-room task} (about 12\,m). Top: generated plan in the
  reconstruction of the laboratory, the corridor and the second room, seen from a
  camera following the human. Bottom: hand-held video of \ours on the \gone at
  the same instants. The box is delivered 30\,cm from the goal. See \vid{4:13}.}
  \label{fig:supp_real_multiroom}
\end{figure*}

\begin{figure*}[t]
  \centering
  \includegraphics[width=\textwidth]{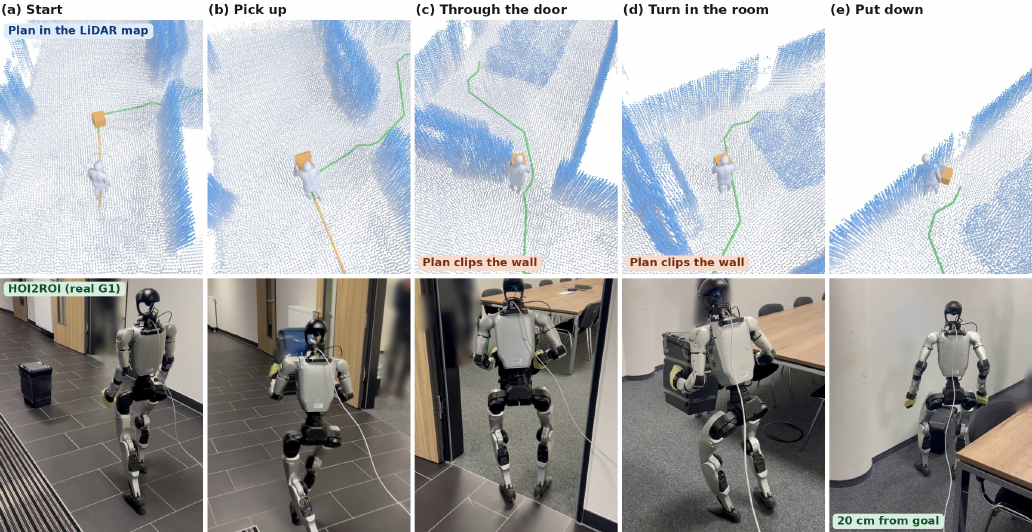}
  \caption{\textbf{Narrow office with a LiDAR-only map.} Top: generated plan in
  the LiDAR point-cloud map (walls in blue); the motion clips the wall at the door
  and in the room (c, d). Bottom: hand-held video of \ours on the \gone at the
  same instants. Avoidance steering keeps the robot clear of the walls, and the
  box is delivered 20\,cm from the goal. See \vid{4:43}.}
  \label{fig:supp_real_narrow}
\end{figure*}

\begin{figure*}[t]
  \centering
  \includegraphics[width=\textwidth]{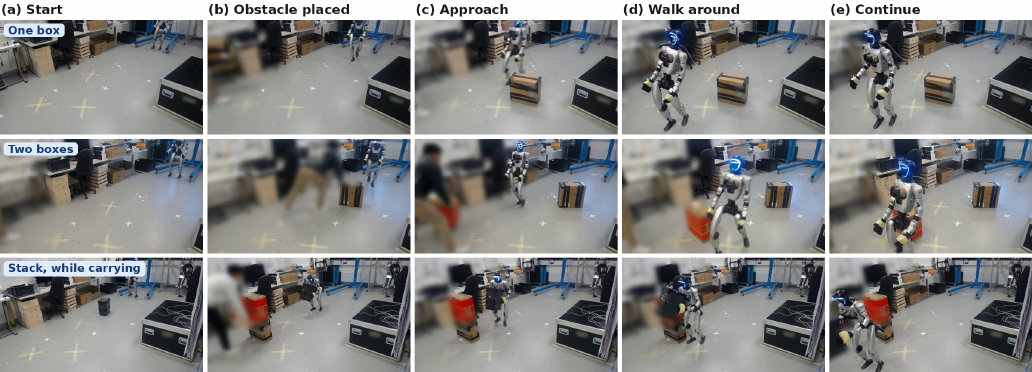}
  \caption{\textbf{Online obstacle avoidance.} Boxes that are not in the map or
  the plan are placed on the route during the run (b); the robot detects them in
  its onboard LiDAR scan and walks around them (c--e). Rows: one box, two boxes,
  and a stack of boxes while carrying the box. See \vid{5:04}.}
  \label{fig:supp_real_avoid}
\end{figure*}

\section{Additional Ablation Studies}
\label{supp:ablations}

We study the design choices of \ours one at a time on \bench, changing a single
component or hyper-parameter of the full model and keeping everything else
fixed. All rows labelled ``ours'' in this section are the same reference policy,
\ours without obstacle avoidance (\cref{tab:ablation_aug_steer}), so that the
effect of each choice is not mixed with avoidance. 

\subsection{Gate, augmentation and steering}
\label{supp:abl_components}

This experiment removes the walking gate, so that the fine-tuned $\mathcal{S}'$
also walks, and then additionally removes augmentation and/or plan steering
(\cref{tab:supp_gate_aug_steer}). Without the gate, success roughly halves in
both settings: fine-tuning on short interaction clips costs $\mathcal{S}'$
part of \sonic's long-range walking, which the gate preserves by leaving the
walk to the original \sonic (\cref{sec:interaction}). Among the ungated
variants, augmentation is still the largest factor and raises success
substantially, so the gain from flaw-aware training does not depend on the gate.
Plan steering, in contrast, does not help an ungated policy. The gate and steering are therefore
complementary: the gate keeps a good walker in control, and steering keeps it on
the plan.

\begin{table*}[htbp]
  \centering
  \setlength{\tabcolsep}{7pt}
  \renewcommand{\arraystretch}{0.9}
  \resizebox{\textwidth}{!}{%
  \begin{tabular}{l ccc *{4}{c}}
    \toprule
    & & & & \multicolumn{2}{c}{Single-room Bench}
    & \multicolumn{2}{c}{Multi-room Scenes} \\
    \cmidrule(lr){5-6} \cmidrule(lr){7-8}
    Method & Aug. & Plan & Gate
    & Pick.$\uparrow$ & $\leq$30\,cm$\uparrow$
    & Pick.$\uparrow$ & $\leq$30\,cm$\uparrow$ \\
    \midrule
    \ours{} 
    & $\checkmark$ & $\checkmark$ & $\checkmark$
    & \textbf{90.9} & \textbf{84.2}
    & \textbf{80.8} & \textbf{64.2} \\
    \midrule
    \ours{} (w/o gate, steering)
    & $\checkmark$ & -- & --
    & \underline{53.6} & \underline{46.4 }
    & \underline{35.4} & \underline{30.8} \\
    \ours{} (w/o gate, aug.)
    & -- & $\checkmark$ & --
    & 26.2  & 20.0 
    & 20.4  & 16.7  \\
    \ours{} (w/o gate, aug., steering)
    & -- & -- & --
    & 24.0  & 19.4 
    & 21.7  & 18.8  \\
    \bottomrule
  \end{tabular}%
  }
  \vspace{-0.3cm}
  \caption{
    \textbf{Without the walking gate, success roughly halves, and augmentation remains the largest factor among the ungated variants.}
    Aug.: flaw-aware augmentation; Plan: latent steering for plan matching (obstacle avoidance is off in all rows); Gate: the released \sonic walks until the hand is 0.55\,m from the box.
     Best in \textbf{bold}, second best \underline{underlined}.
  }
  \label{tab:supp_gate_aug_steer}
  \vspace{-0.4cm}
\end{table*}

\subsection{Gate distance}
\label{supp:abl_gate}

The gate hands control from $\mathcal{S}$ to $\mathcal{S}'$ once a planned wrist
comes within a distance $d_t$ of the planned box (\cref{sec:interaction},
\cref{supp:env}); we vary this threshold (\cref{tab:supp_gate_dist}). Results are
stable between 0.45 and 1.0\,m. Handing over too late likely leaves $\mathcal{S}'$
too little time to align the hands with the box and lowers success in
multi-room scenes, where the robot arrives with more accumulated drift. Handing
over too early lets $\mathcal{S}'$ walk the last part of the approach and lowers
success in single rooms. 

\begin{table}[htbp]
  \centering
  \setlength{\tabcolsep}{7pt}
  \renewcommand{\arraystretch}{0.9}
  \resizebox{\columnwidth}{!}{%
  \begin{tabular}{l *{4}{c}}
    \toprule
    & \multicolumn{2}{c}{Single-room Bench}
    & \multicolumn{2}{c}{Multi-room Scenes} \\
    \cmidrule(lr){2-3} \cmidrule(lr){4-5}
    Gate dist.
    & Pick.$\uparrow$ & $\leq$30\,cm$\uparrow$
    & Pick.$\uparrow$ & $\leq$30\,cm$\uparrow$ \\
    \midrule
    0.25\,m
    & 88.3  & 80.8
    & 71.2  & 58.8 \\
    0.35\,m
    & 88.3  & 81.3 
    & 77.1  & 63.3  \\
    0.45\,m
    & 89.6 & 82.7
    & 77.5  & 62.5 \\
    0.55\,m (ours)
    & \underline{90.9 } & \textbf{84.2 }
    & 80.8  & 64.2  \\
    0.65\,m
    & 90.4 & 82.7
    & 83.3 & 65.4  \\
    0.75\,m
    & \textbf{91.7} & \underline{84.0}
    & 84.6 & \textbf{66.7} \\
    1.0\,m
    & 90.1 & 81.0
    & \textbf{88.8 } & \underline{65.8 } \\
    1.5\,m
    & 84.9& 75.5 
    & \underline{87.9 } & 64.2 \\
    \bottomrule
  \end{tabular}%
  }
  \vspace{-0.3cm}
  \caption{
    \textbf{The gate distance is robust between 0.45 and 1.0\,m; handing over too early (1.5\,m) hurts single rooms, too late (0.25\,m) hurts multi-room scenes.} Distance from the planned wrist to the box at which control passes from the released \sonic to the fine-tuned policy.
    Best in \textbf{bold}, second best \underline{underlined}.
  }
  \label{tab:supp_gate_dist}
  \vspace{-0.4cm}
\end{table}

\subsection{Motion horizon for steering calibration}
\label{supp:abl_horizon}

The steering basis $\mathbf{A}$ is fitted from the pelvis offset $\mathbf{d}_i$
recorded a horizon $t$ after a latent push is applied (3\,s in
\cref{sec:steering}); we refit $\mathbf{A}$ with other horizons
(\cref{tab:supp_read_time}). A 1\,s horizon is too short: the push has barely
moved the pelvis by then, so the fitted basis steers poorly. From 2\,s on, the
basis is reliable; single rooms are insensitive to the horizon, and multi-room
scenes, with longer walks, tend to prefer longer horizons. The basis therefore
only needs a horizon long enough for a push to show its effect on the walk.

\begin{table}[htbp]
  \centering
  \setlength{\tabcolsep}{7pt}
  \renewcommand{\arraystretch}{0.9}
  \resizebox{\columnwidth}{!}{%
  \begin{tabular}{l *{4}{c}}
    \toprule
    & \multicolumn{2}{c}{Single-room Bench}
    & \multicolumn{2}{c}{Multi-room Scenes} \\
    \cmidrule(lr){2-3} \cmidrule(lr){4-5}
    $t$
    & Pick.$\uparrow$ & $\leq$30\,cm$\uparrow$
    & Pick.$\uparrow$ & $\leq$30\,cm$\uparrow$ \\
    \midrule
    1\,s
    & 77.9 & 67.7 
    & 59.2 & 46.2  \\
    2\,s
    & \underline{90.5 } & \underline{82.1 }
    & 76.7  & 59.6  \\
    3\,s (ours)
    & \textbf{90.9 } & \textbf{84.2 }
    & 80.8  & 64.2  \\
    4\,s
    & 88.8 & 82.1 
    & \underline{87.1 } & \textbf{69.2 } \\
    5\,s
    & 89.3 & 81.5
    & \textbf{87.5} & \underline{67.1 } \\
    \bottomrule
  \end{tabular}%
  }
  \vspace{-0.3cm}
  \caption{
    \textbf{A calibration horizon of 1\,s is too short; 2--5\,s perform similarly.} Horizon $t$ after which the pelvis offset $\mathbf{d}_i$ is recorded for steering calibration. Best in \textbf{bold}, second best \underline{underlined}.
  }
  \label{tab:supp_read_time}
  \vspace{-0.4cm}
\end{table}

\subsection{Augmentation components}
\label{supp:abl_aug}
The flaw model of \cref{sec:augmentation} corrupts two parts of the reference:
the hands (wrist offsets and rotations) and the box (pose displacement and
size). We train with only one of them, or none (\cref{tab:supp_hand_box_aug}).
Hand flaws carry most of the gain: they teach $\mathcal{S}'$ to grasp the box
where it is, even when the planned hands float, penetrate, or miss it, which is
a frequent flaw of generated motions (\cref{fig:motivation}). Box flaws
alone help in single rooms but not in multi-room scenes. Combining both is
best, since generated plans contain both kinds of errors.

\begin{table*}[htbp]
    \tiny
  \centering
  \setlength{\tabcolsep}{7pt}
  \renewcommand{\arraystretch}{0.9}
  \resizebox{\textwidth}{!}{%
  \begin{tabular}{l cc *{4}{c}}
    \toprule
    & \multicolumn{2}{c}{Aug.}
    & \multicolumn{2}{c}{Single-room Bench}
    & \multicolumn{2}{c}{Multi-room Scenes} \\
    \cmidrule(lr){2-3} \cmidrule(lr){4-5} \cmidrule(lr){6-7}
    Method & Hand & Box
    & Pick.$\uparrow$ & $\leq$30\,cm$\uparrow$
    & Pick.$\uparrow$ & $\leq$30\,cm$\uparrow$ \\
    \midrule
    \ours{} 
    & $\checkmark$ & $\checkmark$
    & \textbf{90.9} & \textbf{84.2 }
    & \textbf{80.8 } & \textbf{64.2 } \\
    \ours{} (hand aug.\ only)
    & $\checkmark$ & --
    & \underline{89.2} & \underline{79.3 }
    & \underline{74.2 } & \underline{62.5 } \\
    \ours{} (box aug.\ only)
    & -- & $\checkmark$
    & 83.9 & 75.4 
    & 60.4  & 48.3  \\
    \ours{} (w/o aug.)
    & -- & --
    & 79.5 & 66.4 
    & 64.1 & 49.5  \\
    \bottomrule
  \end{tabular}%
  }
  \vspace{-0.3cm}
  \caption{
    \textbf{Hand flaws carry most of the augmentation gain; both together are best.}
    Hand: wrist/hand corruptions of the reference; Box: box-position corruptions.  Best in \textbf{bold}, second best \underline{underlined}.
  }
  \label{tab:supp_hand_box_aug}
  \vspace{-0.4cm}
\end{table*}

\subsection{Steering calibration: push radius and gain}
\label{supp:abl_push_gain}
Steering has two hyper-parameters (\cref{sec:steering}, \cref{supp:steering}):
the radius $\|\mathbf{u}\|$ of the random latent pushes used to calibrate the
basis, and the gain $k$ that turns the plan error into a steering command
(\cref{eq:steer}). Success hardly changes with the push radius
(\cref{tab:supp_push_radius}), so the calibration does not depend on how
strongly the token is pushed. Steering also works over a wide range of gains
(\cref{tab:supp_gain}); very high gains slightly degrade success, as the robot
over-reacts to small errors, and lower gains are on par in multi-room scenes.
Neither parameter needs careful tuning.

\begin{table}[htbp]
  \centering
  \setlength{\tabcolsep}{7pt}
  \renewcommand{\arraystretch}{0.9}
  \resizebox{\columnwidth}{!}{%
  \begin{tabular}{l *{4}{c}}
    \toprule
    & \multicolumn{2}{c}{Single-room Bench}
    & \multicolumn{2}{c}{Multi-room Scenes} \\
    \cmidrule(lr){2-3} \cmidrule(lr){4-5}
    $\|\mathbf{u}\|$
    & Pick.$\uparrow$ & $\leq$30\,cm$\uparrow$
    & Pick.$\uparrow$ & $\leq$30\,cm$\uparrow$ \\
    \midrule
    0.25 (ours)
    & \textbf{90.9 } & \textbf{84.2 }
    & \underline{80.8 } & 64.2 \\
    0.5
    & \underline{90.3 } & \underline{83.0}
    & 80.0  & \underline{65.4 } \\
    0.75
    & 89.5 & 82.3
    & 78.7 & 60.4 \\
    1.0
    & \underline{90.3} & \underline{83.0}
    & \textbf{82.5} & \textbf{66.2 } \\
    \bottomrule
  \end{tabular}%
  }
  \vspace{-0.3cm}
  \caption{
    \textbf{Steering is insensitive to the calibration push radius.} Radius $\|\mathbf{u}\|$ of the latent pushes used to fit the steering basis. Best in \textbf{bold}, second best \underline{underlined}.
  }
  \label{tab:supp_push_radius}
  \vspace{-0.4cm}
\end{table}

\begin{table}[htbp]
  \centering
  \setlength{\tabcolsep}{7pt}
  \renewcommand{\arraystretch}{0.9}
  \resizebox{\columnwidth}{!}{%
  \begin{tabular}{l *{4}{c}}
    \toprule
    & \multicolumn{2}{c}{Single-room Bench}
    & \multicolumn{2}{c}{Multi-room Scenes} \\
    \cmidrule(lr){2-3} \cmidrule(lr){4-5}
    $k$
    & Pick.$\uparrow$ & $\leq$30\,cm$\uparrow$
    & Pick.$\uparrow$ & $\leq$30\,cm$\uparrow$ \\
    \midrule
    40
    & 89.6 & 82.7 
    & \textbf{85.0 } & \textbf{65.8} \\
    80
    & 89.7  & \underline{83.2 }
    & \textbf{85.0 } & \textbf{65.8 } \\
    160 (ours)
    & \textbf{90.9} & \textbf{84.2}
    & \underline{80.8} & \underline{64.2} \\
    320
    & \underline{90.1 } & 82.7 
    & 77.9 & 63.7 \\
    640
    & 88.2  & 80.3 
    & 78.8 & 62.9 \\
    \bottomrule
  \end{tabular}%
  }
  \vspace{-0.3cm}
  \caption{
    \textbf{Steering works over a wide range of gains.} Gain $k$ per m, displacement capped at 15\,cm. Best in \textbf{bold}, second best \underline{underlined}.
  }
  \label{tab:supp_gain}
  \vspace{-0.4cm}
\end{table}

\subsection{Steering model}
\label{supp:abl_steer_model}
Online steering maps a desired pelvis displacement to a token shift through a
linear basis fitted by ridge regression (\cref{sec:steering}). We replace this
map by PCA-restricted linear maps (8, 16, or 32 components), kernel ridge
regression, support vector regression, and an MLP, all fitted on the same
calibration data (\cref{tab:supp_steer_model}). None of them improves on
the linear map, and the MLP is clearly worse. A linear map is therefore enough
to steer \sonic through its token space, and it keeps the steering simple,
fast, and free of training.

\begin{table}[htbp]
  \centering
  \setlength{\tabcolsep}{7pt}
  \renewcommand{\arraystretch}{0.9}
  \resizebox{\columnwidth}{!}{%
  \begin{tabular}{l *{4}{c}}
    \toprule
    & \multicolumn{2}{c}{Single-room Bench}
    & \multicolumn{2}{c}{Multi-room Scenes} \\
    \cmidrule(lr){2-3} \cmidrule(lr){4-5}
    Steering model
    & Pick.$\uparrow$ & $\leq$30\,cm$\uparrow$
    & Pick.$\uparrow$ & $\leq$30\,cm$\uparrow$ \\
    \midrule
    Linear (ours)
    & \textbf{90.9 } & \textbf{84.2}
    & 80.8  & 64.2  \\
    PCA-8
    & 89.7  & 82.1 
    & 80.8 & 63.7 \\
    PCA-16
    & \underline{90.5 } & \underline{83.3}
    & \underline{81.2} & \underline{65.0} \\
    PCA-32
    & 89.1  & 81.4 
    & 80.4  & \textbf{66.3 } \\
    Kernel ridge
    & 88.5  & 81.4 
    & 80.8  & 60.8  \\
    SVR
    & 89.4  & 82.2 
    & \textbf{82.9 } & \underline{65.0 } \\
    MLP
    & 86.5  & 79.9 
    & 73.3  & 55.8  \\
    \bottomrule
  \end{tabular}%
  }
  \vspace{-0.3cm}
  \caption{
    \textbf{A linear steering map is as good as nonlinear alternatives.}
    Model used to map the desired pelvis offset to a latent push for steering. Best in \textbf{bold}, second best \underline{underlined}.
  }
  \label{tab:supp_steer_model}
  \vspace{-0.4cm}
\end{table}

\subsection{World-frame body position error}
\label{supp:abl_body}
Fid.\ in \cref{tab:main} only measures how well the robot pelvis follows the
plan. To also account for the orientation and articulation of the whole body,
we report the world-frame body position error $E^{\mathrm{body}}$. With $\mathbf{X}^{(i)}_t$ and
$\mathbf{X}^{(i),\mathrm{ref}}_t$ the simulated and planned world-frame
positions of body $i$, obtained through forward kinematics, and $\mathcal{B}$
the 14 bodies tracked by \sonic,
\begin{equation}
E^{\mathrm{body}} =
\frac{\sum_{t=1}^{T-1} \Delta d_t \,
\frac{1}{|\mathcal{B}|}\sum_{i\in\mathcal{B}}
\|\mathbf{X}^{(i)}_t-\mathbf{X}^{(i),\mathrm{ref}}_t\|_2}
{\sum_{t=1}^{T-1}\Delta d_t},
\label{eq:supp_body}
\end{equation}
where $\Delta d_t$ is the same per-frame weight as in \cref{eq:fid}.
\Cref{tab:supp_body_err} shows the same ranking as Fid.\ in \cref{tab:main}.
Baselines that drift from the plan over long walks have errors of 0.50 to
6.86\,m, and the errors grow in multi-room scenes, where the walks are longer.
\ours stays within 0.13 / 0.19\,m of the plan, about four times closer than
\sonic, so latent steering keeps the whole body, not only the pelvis, on the
plan.

\begin{table}[htbp]
  \centering
  \setlength{\tabcolsep}{7pt}
  \renewcommand{\arraystretch}{0.9}
  \resizebox{\columnwidth}{!}{%
  \begin{tabular}{l ccc}
    \toprule
    Method
    & Single-room Bench & Multi-room Scenes & All \\
    \midrule
    OmniRetarget~\cite{yang2025omniretarget}
    & 2.00 & 6.86 & 2.67 \\
    ResMimic~\cite{zhao2025resmimic}
    & 1.79 & 5.34 & 2.28 \\
    ULTRA~\cite{he2026ultra}
    & 0.94 & 1.84 & 1.06 \\
    OmniContact~\cite{yu2026omnicontact}
    & 0.55 & 1.84 & 0.73 \\
    SceneBot~\cite{chen2026scenebot}
    & 0.75 & 1.46 & 0.85 \\
    \sonic~\cite{Luo_2026}
    & \underline{0.50} & \underline{0.70} & \underline{0.53} \\
    \midrule
    \ours
    & \textbf{0.13} & \textbf{0.19} & \textbf{0.14} \\
    \bottomrule
  \end{tabular}%
  }
  \vspace{-0.3cm}
  \caption{
    \textbf{\ours keeps the whole body closest to the plan.}
    World-frame body position error $E^{\mathrm{body}}$ (m, $\downarrow$,
    \cref{eq:supp_body}).
    Best in \textbf{bold}, second best \underline{underlined}.
  }
  \label{tab:supp_body_err}
  \vspace{-0.4cm}
\end{table}

\subsection{Pose quality of the tracked motion}
\label{supp:abl_mpjpe}
Fine-tuning, augmentation, and steering change how the robot moves. We check
that they do not degrade the quality of the retargeted pose, \ie how well the
robot reproduces the body posture of the plan, by using the mean per-joint
position error (MPJPE) between the simulated and planned body positions. With $\mathbf{x}^{(i)}_t$ and $\mathbf{x}^{(i),\mathrm{ref}}_t$
denoting the simulated and planned pelvis-relative positions
of body $i$, obtained through forward kinematics and expressed
in their respective pelvis coordinate frames, and
$\mathcal{B}$ the 13 bodies tracked by SONIC excluding the pelvis.\begin{equation}
E^{\mathrm{MPJPE}} =
\frac{
\sum_{t=1}^{T-1} \Delta d_t
\frac{1}{|\mathcal{B}|}
\sum_{i\in\mathcal{B}}
\left\|
\mathbf{x}^{(i)}_t -
\mathbf{x}^{(i),\mathrm{ref}}_t
\right\|_2
}{
\sum_{t=1}^{T-1} \Delta d_t
},
\end{equation}
where where \cref{tab:supp_mpjpe} shows that \ours tracks the planned posture with an
MPJPE of 5.07\,cm, within 0.41\,cm of the original \sonic (4.66\,cm). Augmentation and
plan steering do not change MPJPE noticeably. Removing the walking gate is the only change that clearly degrades the
pose (6.82 / 12.00\,cm), as the fine-tuned policy then also walks, which it was
not trained for (\cref{supp:abl_components}). Our method therefore improves
task success (\cref{tab:main}) without lowering the quality of the retargeted
pose.

\begin{table*}[htbp]
  \centering
  \setlength{\tabcolsep}{7pt}
  \renewcommand{\arraystretch}{0.9}
  \resizebox{\textwidth}{!}{%
  \begin{tabular}{l cccc ccc}
    \toprule
    & & \multicolumn{2}{c}{Steer.} & & & & \\
    \cmidrule(lr){3-4}
    Method & Aug. & Plan & Avoid. & Gate
    & Single-room Bench & Multi-room Scenes & All \\
    \midrule
    \sonic{} (original)
    & -- & -- & -- & --
    & \textbf{4.67} & \textbf{4.63} & \textbf{4.66} \\
    \midrule
    \ours{} (w/o avoid.)
    & $\checkmark$ & $\checkmark$ & -- & $\checkmark$
    & 4.96 & 5.41 & 5.02 \\
    \ours{} (w/o aug., avoid.)
    & -- & $\checkmark$ & -- & $\checkmark$
    & 5.05 & 5.67 & 5.14 \\
    \ours{} (w/o steering)
    & $\checkmark$ & -- & -- & $\checkmark$
    & \underline{4.93} & \underline{5.30} & \underline{4.98} \\
    \ours{} (w/o gate, avoid.)
    & $\checkmark$ & $\checkmark$ & -- & --
    & 6.82 & 12.00 & 7.54 \\
    \ours{}
    & $\checkmark$ & $\checkmark$ & $\checkmark$ & $\checkmark$
    & 5.02 & 5.36 & 5.07 \\
    \bottomrule
  \end{tabular}%
  }
  \vspace{-0.3cm}
  \caption{
    \textbf{\ours does not degrade the quality of the retargeted pose.}
    MPJPE (cm, $\downarrow$) between the simulated and planned body positions.
    Best in \textbf{bold}, second best \underline{underlined}.
  }
  \label{tab:supp_mpjpe}
  \vspace{-0.4cm}
\end{table*}

\subsection{Out-of-distribution robustness}
\label{supp:ood}
We test the full policy on \bench while moving one factor outside the range
seen in training and in the standard evaluation (\cref{supp:randomization},
\cref{sec:bench}): larger and smaller boxes, heavier boxes, lower and higher
floor friction, a more slippery box, and stronger pushes (\cref{tab:supp_ood}).
Success degrades gracefully for box size, box friction, and pushes. Heavy boxes
and low floor friction are the hardest: both demand forces the policy never
needed in training, and they hurt most in multi-room scenes, where the robot
carries the box for longer.

\begin{table}[htbp]
  \centering
  \setlength{\tabcolsep}{7pt}
  \renewcommand{\arraystretch}{0.9}
  \resizebox{\columnwidth}{!}{%
  \begin{tabular}{l cc}
    \toprule
    Factor & Single-room Bench & Multi-room Scenes \\
    \midrule
    Box 30--35 / 35--40\,cm          & 84.2 / 69.3        & 79.2 / 49.6        \\
    Box 20--25\,cm                   & 68.8               & 40.8               \\
    Mass 1 / 1.5\,kg             & 81.9 / 72.1  & 68.8 / 46.4  \\
    Floor friction 1.5 / 0.5 / 0.3   & 89.3 / 76.7 / 31.6 & 82.4 / 67.2 / 18.4 \\
    Box friction 0.5 / 0.25 / 0.1    & 89.3 / 87.9 / 81.9 & 77.6 / 71.2 / 62.4 \\
    Pushes 1$\times$ / 2$\times$     & 86.5 / 78.6        & 76.0 / 61.6        \\
    \bottomrule
  \end{tabular}%
  }
  \vspace{-0.3cm}
  \caption{
    \textbf{\ours degrades gracefully outside the training range; heavy boxes and low floor friction are the hardest.}.
  }
  \label{tab:supp_ood}
  \vspace{-0.4cm}
\end{table}

\section{Failure Cases and Limitations}
\label{supp:failures}

\subsection{Limitations}
\label{supp:limitations}
We discuss the main limitations of our approach and how future work could
address them.

\paragraph{Pick-up and put-down at floor level only.}
The box is always picked up from and put down on the floor, since the HOI
generators and our training motions cover lifting a box from the ground; tasks
that start or end on a table or a shelf are not covered. Still, floor-level
transport is common in practice, and the flaw-aware training and the steering
make no assumption about the support surface. Conditioning the
generator on the height of the support surface and adding training motions
with elevated grasps and releases would extend it to tables and shelves.

\paragraph{Human scaled to the robot's size.}
The HOI generators synthesize adult-sized humans, while the \gone is 1.32\,m
tall. We therefore scale the generation uniformly: the path is scaled up to the
generator's human, and the output, human and box, is scaled back down.
This uniform scaling is an approximation: a scaled adult
keeps adult body proportions, which differ from the robot's, the generated box
shrinks with the human (to about 25\,cm), and since positions are scaled but
not time, the motion becomes slower than the original. Even so, the generators
are used unmodified, and the retargeting and the policy absorb the remaining
mismatch, including the difference to the real box
(\cref{supp:real_plan}). Generators conditioned on the body shape, or trained
for the robot's embodiment, would avoid this approximation.

\paragraph{No correction once a plan executes.}
Once a plan is accepted, the reference is executed to its end, even when the
task has already failed, \eg when the grasp misses or the box slips out of the
hands. Nothing detects a failed grasp or a dropped box, and the only recovery is
to localize, measure the box and plan again, which takes minutes. In practice,
the flaw-aware policy and the online steering already correct much of what
would otherwise make a plan fail, the flaws of the generated motion and the
drift of the robot (\cref{supp:real_plan}), so most trials need no recovery.
A grasp monitor (\eg from hand and wrist torques, or by tracking the box with
the LiDAR), combined with a faster generator that re-generates only the
remaining part of the motion, would close this loop.

\begin{figure}
    \centering
    \includegraphics[width=\linewidth]{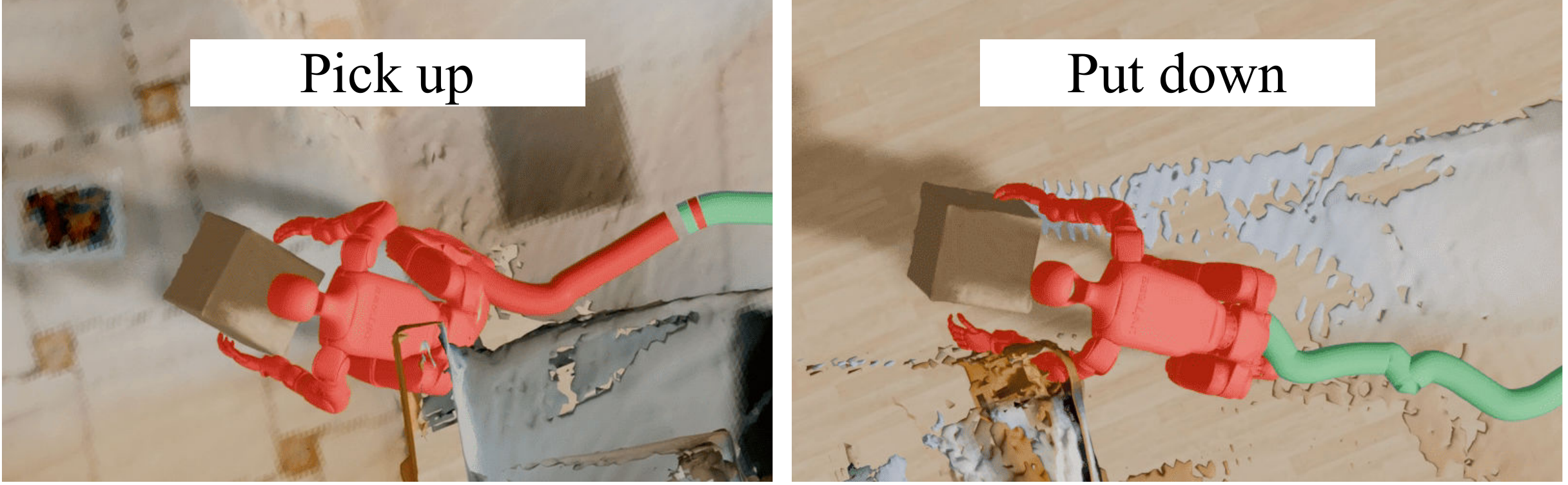}
    \caption{\textbf{Pick-up and put-down leave little room to avoid collision.} Some box and goal locations force the robot into the scene in order to grasp and release the box. \textbf{Left:} collision while picking up the box. \textbf{Right:} collision while putting the box down.}
    \label{fig:supp_limit_collsion}
\end{figure}

\paragraph{Limited avoidance during pick-up and put-down.}
Avoidance acts on the pelvis while walking. While the robot crouches, grasps,
lifts or releases the box, the body must stay aligned with the box, so an
obstacle close to the box or to the goal can hardly be avoided without breaking
the grasp. These phases are, however, short and take place at locations
chosen by the task, where the plan is already checked for clearance
(\cref{supp:real_plan}). Whole-body avoidance under the
contact constraints, \eg approaching the box from another side and
re-generating the grasp accordingly, is a natural next step.

\end{document}